\documentclass[final,3p,times]{elsarticle}
\usepackage{graphicx}
\usepackage{subcaption}
\usepackage{float}
\usepackage{booktabs} 
\usepackage{mathtools} %
\usepackage{amsmath}   %
\usepackage{indentfirst}
\usepackage{amssymb}
\usepackage{lineno}
\usepackage{enumitem}
\usepackage{multirow}
\usepackage[utf8]{inputenc}
\usepackage[T1]{fontenc}
\usepackage[linesnumbered,ruled,vlined]{algorithm2e}
\usepackage[colorlinks,linkcolor=red,anchorcolor=green,citecolor=blue]{hyperref}
\usepackage{xcolor}
\usepackage[justification=centering]{caption}

\SetAlgoInsideSkip{smallskip}
\SetAlgoSkip{smallskip}
\DeclareMathOperator*{\argmin}{arg\,min}

\newtheorem{definition}{Definition}[section]

\newtheorem{proposition}[definition]{Proposition}
\newenvironment{proof}[1][Proof]{\textbf{#1.} }{\hfill$\square$\par\vspace{1ex}}

\journal{Advanced Engineering Informatics} 

\begin{document}
	\begin{frontmatter}
		\title{Adaptive Fusion of Fuzzy and Crisp Regimes for Renewable-Energy Forecasting: A Neutrosophic Random Forest Framework} 
		
		\author[ung,izum]{ Shafqat Iqbal}
		\ead{shafqat.iqbal@ung.si}

		\author[dtu]{Xiufeng Liu\corref{cor}}
		\cortext[cor]{Corresponding author.}
		\ead{xiuli@dtu.dk}

		\address[ung]{University of Nova Gorica, Vipavska cesta 13, 5000 Nova Gorica, Slovenia}
		\address[izum]{IZUM - Institute of Information Science, Pre\v{s}ernova ulica 17, 2000 Maribor, Slovenia}
		\address[dtu]{Department of Technology, Management and Economics, Technical University of Denmark, 2800 Kgs. Lyngby, Denmark}

	\begin{abstract}
	\label{abs:dt_framework}
	Accurate solar and wind power forecasting is required for reserve allocation, storage scheduling, market participation, and secure grid operation. The intermittency, nonlinearity, regime changes, and measurement uncertainty of renewable generation limit forecasting models that use only lagged observations. This paper proposes an adaptive Dual-Clustering Neutrosophic Random Forest (DCN-RF) framework for direct multi-horizon generation forecasting. Fuzzy C-Means (FCM) memberships and normalized K-Means proximity distributions identify complementary gradual and compact operating regimes. After centroid-based cluster alignment, training-only inverse-reconstruction error weights fuse both representations. The fused distribution yields dominant-regime support (Truth), normalized membership entropy (Indeterminacy), and cross-partition disagreement (Falsity), while avoiding algebraically redundant uncertainty descriptors. A global Random Forest and membership-weighted local experts generate complementary forecasts; chronological-validation confidence gating and shrinkage retain regime-specific corrections only when they improve stable out-of-sample performance. This enriched representation enables the model to capture complex nonlinear relationships while explicitly accounting for uncertainty associated with transitional operating conditions. Comprehensive experiments conducted on  eight hourly solar and wind series from Belgium, France, Germany, and Spain at 1-, 3-, 6-, 12-, and 24-hour horizons. Against persistence, statistical, machine-learning, and clustering ablations, DCN-RF achieves the lowest mean one step RMSE rank (1.375), ranking first on six of eight datasets. Holm-adjusted Diebold–Mariano tests across 400 dataset–horizon–comparator cases identify 251 significant wins, 134 statistically indistinguishable outcomes, and 15 losses; against the information-matched RF benchmark, DCN-RF records 30 wins and no losses. The results support DCN-RF as a competitive, uncertainty-aware forecasting component for renewable-energy decision support, while
	not implying universal superiority on every dataset and horizon.

\end{abstract}
		
		
	\end{frontmatter}

	\section{Introduction}
	\label{sec:intr}
	The global energy sector is undergoing a significant transformation towards sustainability, driven by the imperative to mitigate climate change and reduce reliance on fossil fuels \cite{sorensen2023recent}. Renewable energy sources, particularly solar photovoltaic (PV) and wind power, are central to this transition \cite{hong2020energy}. Driven by ambitious climate policies, rapid technological advancements, and declining installation costs, renewable energy has become one of the fastest-growing sources of electricity generation worldwide \cite{ang2022comprehensive}. However, the increasing penetration of multiple renewable energy sources introduces substantial operational challenges owing to their inherent variability and intermittency, which are strongly influenced by complex meteorological phenomena \cite{iung2023review}. Consequently, accurate power generation forecasting of multiple renewable energy sources has become essential for the efficient power scheduling, operation, and management of renewable energy systems, while also supporting grid stability, economic dispatch, energy storage management, and electricity market participation \cite{basmadjian2023assessing, pierro2022impact}. Reliable forecasts enable system operators to anticipate fluctuations in renewable generation, improve the balance between electricity supply and demand, reduce dependence on carbon-intensive reserve generation, and facilitate higher penetration levels of clean energy into modern power systems \cite{hong2020energy}. Developing advanced data-driven forecasting frameworks capable of modelling the complex behaviour and uncertainty of renewable energy generation has therefore become an important research challenge in engineering informatics and intelligent energy management \cite{xu2024copula, zheng2024interpretable}.
	
	Forecasting renewable energy generation remains intrinsically challenging owing to the stochastic nature of the underlying physical processes governing solar and wind power production. Solar irradiance is affected by dynamic cloud cover and atmospheric conditions, whereas wind generation depends on rapidly changing wind fields, turbulence, and local topography \cite{sorensen2023recent, hong2020energy}. These factors produce highly nonlinear, intermittent, and multi-modal power generation patterns corresponding to different operating regimes, such as clear-sky and overcast conditions or low- and high-wind scenarios, together with frequent transitional states \cite{iung2023review}. In addition, measurement noise, missing observations, and sensor uncertainties further complicate the forecasting process \cite{benti2023forecasting}. Consequently, forecasting models must not only learn complex temporal dependencies and nonlinear relationships but also explicitly characterize the uncertainty associated with renewable energy generation to support reliable scheduling and operational decision-making in renewable energy systems \cite{safaei2023adaptation}.
	
	A wide variety of forecasting methods has been applied to renewable energy generation, encompassing statistical time-series models like ARIMA and Exponential Smoothing \cite{wu2021ensemble, alkandari2024solar}, physical models based on numerical weather predictions \cite{bauer2015quiet}, conventional machine learning techniques such as Support Vector Regression (SVR) and Artificial Neural Networks (ANNs) \cite{mahmud2021machine, akhter2019review}, and various hybrid approaches \cite{moosavi2019learning, lin2018multi, gu2025explainable}. More recently, deep learning techniques, such as Recurrent Neural Networks (RNN), Long Short-Term Memory (LSTM), Gated Recurrent Units (GRU), Convolutional Neural Networks (CNN), and Transformer-based architectures, have further improved forecasting accuracy by automatically learning hierarchical temporal representations from large-scale datasets  \cite{lim2021nationwide, hu2024temporal, qiu2024novel, wang2024adaptive, xu2025deep, wang2025novel}. Despite these advances, several limitations remain. Statistical models often struggle with the pronounced non-linearities and non-stationarities characteristic of renewable energy generation \cite{wu2021ensemble}. Machine-learning and deep-learning approaches provide greater modelling flexibility but are frequently sensitive to data quality, susceptible to over fitting, and generally lack explicit mechanisms for representing uncertainty associated with renewable operating regimes \cite{mahmud2021machine, ibrahim2022machine}. Although hybrid models attempt to combine complementary techniques, they often integrate individual components in an ad hoc manner or fail to
	systematically represent the uncertainty arising from renewable power generation variability and model limitations \cite{moonchai2020short}. Consequently, a significant research gap remains in developing forecasting frameworks that simultaneously identify renewable energy operating regimes, explicitly model uncertainty, and improve forecasting accuracy for multiple renewable energy sources. Addressing this challenge is essential for supporting reliable power scheduling and intelligent energy management in future renewable energy systems \cite{wang2023tracking}.
	
	To explicitly represent uncertainty in complex decision-making problems, fuzzy set theory and its extensions have been extensively investigated over the past several decades. Since the introduction of fuzzy sets by Zadeh \cite{zadeh1965fuzzy}, numerous variants, including intuitionistic fuzzy sets \cite{atanassov1999intuitionistic}, type-2 fuzzy sets \cite{mendel2002type}, hesitant fuzzy sets \cite{torra2010hesitant}, and Pythagorean fuzzy sets \cite{yager2015properties}, have been proposed to improve the representation of imprecise, ambiguous, and uncertain information. Owing to their ability to model uncertainty beyond conventional probabilistic approaches, these theories have been successfully applied in renewable energy forecasting, intelligent control, pattern recognition, image processing, and engineering decision-support systems, where reliable uncertainty modelling is essential for informed operational decision-making.
	
	Among these uncertainty modelling paradigms, neutrosophic set theory, introduced by Smarandache \cite{smarandache1998neutrosophy}, has attracted considerable attention because it characterizes each observation through three independent components, namely Truth ($T$), Indeterminacy ($I$), and Falsity ($F$). Unlike classical fuzzy sets, which describe uncertainty using only a single membership degree, neutrosophic sets explicitly distinguish certainty from ambiguity and contradiction, thereby providing a richer mathematical framework for representing incomplete, inconsistent, and indeterminate information. Consequently, neutrosophic theory has been successfully applied in image segmentation, medical diagnosis, pattern recognition, multi-criteria decision making, and intelligent information systems  \cite{ye2014multicriteria, abdel2019hybrid}. More recently, its application has expanded to forecasting problems, demonstrating that incorporating explicit uncertainty information can improve prediction reliability, particularly for highly nonlinear and uncertain datasets \cite{edalatpanah2024hybrid}.
	
	Forecasting studies have used statistical, machine-learning, and hybrid models to improve predictive accuracy for renewable generation \cite{hong2020energy,benti2023forecasting}. Related studies use fuzzy clustering with hesitant fuzzy information and modified smoothing, or use fuzzy memberships to represent changing volatility regimes \cite{iqbal2020hesitant,iqbal2026volatility}. Neutrosophic representations have also been used in financial time-series forecasting \cite{edalatpanah2024hybrid}. These studies motivate a distinct question for renewable power forecasting: how can a model use both gradual and compact operating regimes, together with the disagreement between their cluster assignments?
	
	Motivated by these limitations, this paper proposes a novel Dual Clustering Neutrosophic Random Forest (DCN-RF) framework for accurate and uncertainty-aware power generation forecasting of multiple renewable energy sources. The proposed framework integrates complementary clustering techniques, neutrosophic uncertainty representation, and regime-adaptive ensemble learning within a unified forecasting architecture. First,
	historical renewable generation observations are characterized independently using Fuzzy C-Means (FCM) and K-Means clustering. FCM captures gradual transitions among operating regimes through fuzzy memberships, whereas
	K-Means provides complementary information about compact and dominant operating states. After aligning the cluster structures, the two membership representations are adaptively fused using reconstruction-error-based weights
	estimated from the training data. The resulting fused membership distribution is subsequently used to construct a Truth descriptor representing dominant-regime support, an entropy-based Indeterminacy descriptor representing
	membership ambiguity, and a disagreement-based Falsity descriptor quantifying the discrepancy between the FCM and K-Means representations.
	
	The resulting temporal-neutrosophic representation combines the fused membership vector, Truth, Indeterminacy, Falsity, the categorical dominant operating regime, and observable temporal predictors. Forecasting is then performed using a regime-adaptive Random Forest architecture comprising a
	global Random Forest predictor and membership-weighted local Random Forest experts. Validation-selected regime aggregation, confidence gating, and shrinkage toward an information-matched Random Forest reference are employed
	to retain regime-specific corrections only when they provide stable predictive improvements. In this way, DCN-RF exploits both nonlinear temporal dependencies and clustering-derived uncertainty information while maintaining
	a fair observable information set relative to the conventional machine-learning benchmarks.
	
	The principal contributions of this work are summarized as follows. 1) A novel Dual Clustering Neutrosophic Random Forest (DCN-RF) forecasting framework integrates complementary fuzzy and crisp clustering information with a regime-adaptive Random Forest architecture while retaining a common observable temporal information set for fair comparison with conventional machine-learning benchmarks. ;2) An adaptive dual-clustering uncertainty representation is introduced
	in which aligned FCM memberships and normalized K-Means proximity distributions are fused using  reconstruction-error-based weights estimated exclusively from the development data; 3)  A mathematically bounded and non-redundant neutrosophic encoding in which Truth measures dominant-regime support, Indeterminacy measures normalized membership entropy, and Falsity measures cross-partition disagreement; 4) A regime-adaptive forecasting mechanism that combines a global learner with membership-weighted local experts and uses chronological-validation gating and shrinkage to reject unstable regime corrections; and 5) A leakage-free direct multi-horizon evaluation on eight European solar and wind datasets, from Belgium, France, Germany, and Spain. Comparisons with persistence, statistical, machine-learning, and clustering-based forecasting models, together with ranking analysis and Holm-adjusted Diebold-Mariano tests.  
	
	The remainder of this paper is organized as follows. Section~\ref{sec:critical_review} details the theoretical underpinnings of the proposed framework and formalizes the renewable energy forecasting problem. Section~\ref{sec:Background} details the theoretical underpinnings of the proposed framework and formalizes the renewable energy forecasting problem. Section~\ref{sec:proposed_model} provides a comprehensive description of the proposed hybrid framework. Section~\ref{sec:results} presents the experimental setup, results and discusses the findings and implications of the research. Finally, Section~\ref{sec:conclusion_futurework} concludes the paper and outlines directions for future work.
	
		\section{Critical Review and Research Positioning}
		\label{sec:critical_review}
		
		\subsection{Comparative evolution of renewable-generation forecasting}
		Renewable-generation forecasting has evolved from persistence and statistical time-series models to physical, machine-learning, deep-learning, and hybrid architectures. Persistence and seasonal persistence remain indispensable operational references because they expose whether a complex method adds value beyond short-term autocorrelation. Exponential smoothing and ARIMA-family models offer transparent temporal structure but can be restrictive under nonlinear ramps, heteroscedasticity, and changing solar or wind regimes \cite{wu2021ensemble,alkandari2024solar}. Physical forecasting incorporates numerical weather prediction and system knowledge, thereby improving causal relevance, although performance depends on meteorological-input quality, spatial resolution, and computational resources \cite{bauer2015quiet}.
		
		Machine-learning models such as SVM, artificial neural networks, and Random Forest relax linear assumptions and capture nonlinear predictor interactions \cite{mahmud2021machine,akhter2019review}. Deep recurrent, convolutional, and attention-based architectures extend this capability to high-dimensional temporal representations \cite{lim2021nationwide,hu2024temporal,qiu2024novel,wang2024adaptive}. Their flexibility, however, does not automatically identify physically meaningful operating regimes or distinguish regime ambiguity from disagreement between alternative data partitions. Hybrid and clustering-assisted models address part of this limitation, but clustering is frequently used only to split the sample before prediction; the uncertainty contained in soft memberships and cross-partition inconsistency is then discarded \cite{moosavi2019learning,lin2018multi,moonchai2020short}. Table~\ref{tab:critical_synthesis} provides a decision-oriented comparison.
		
		\begin{table*}[htbp]
			\centering
			\caption{Critical comparison of renewable-power forecasting paradigms and the methodological position of DCN-RF.}
			\label{tab:critical_synthesis}
			\scriptsize
			\setlength{\tabcolsep}{4pt}
			\renewcommand{\arraystretch}{1.12}
			\begin{tabular}{p{2.4cm}p{3.4cm}p{3.9cm}p{4.5cm}}
				\toprule
				\textbf{Paradigm} & \textbf{Principal strength} & \textbf{Recurring limitation} & \textbf{Implication for the present study} \\
				\midrule
				Persistence and seasonal baselines \cite{wu2021ensemble} & Transparent, computationally inexpensive, and operationally interpretable & May respond poorly to ramps and changing generation regimes & Retained as reference baselines at every horizon \\
				Statistical time-series models \cite{wu2021ensemble,alkandari2024solar} & Explicit representation of temporal and seasonal structure & Parametric assumptions can be restrictive for nonlinear and non-stationary generation & ETS, ARIMA, and SARIMA are included as conventional comparators \\
				Physical/NWP models \cite{bauer2015quiet} & Meteorologically grounded forecasting & Performance depends on meteorological-forecast quality, spatial resolution, and system metadata & Motivates future multidimensional weather integration; not claimed in the present univariate design \\
				Machine learning \cite{mahmud2021machine,akhter2019review} & Flexible nonlinear approximation and interaction modelling & Operating-regime uncertainty is commonly implicit, and unequal information sets can confound comparisons & SVM and an information-matched RF isolate learner and feature effects \\
				Deep learning \cite{lim2021nationwide,hu2024temporal,qiu2024novel,wang2024adaptive} & Automatic learning of high-dimensional temporal representations & Often data- and computation-intensive, with limited intrinsic transparency & Treated as a complementary future benchmark rather than included in the present controlled comparison \\
				Single-clustering hybrids \cite{moosavi2019learning,lin2018multi,moonchai2020short} & Regime-specific learning and local specialization & Dependence on one partition can omit transition ambiguity or disagreement between alternative partitions & FCM-RF and KMC-RF provide component ablations \\
				DCN-RF (present study) & Aligned fuzzy/crisp regime evidence, bounded uncertainty descriptors, and local/global learning & Current evidence is univariate and point-forecast based and uses static development-sample partitions & Evaluated through leakage-free multi-horizon tests, ablations, ranks, and paired inference \\
				\bottomrule
			\end{tabular}
		\end{table*}
		
		\subsection{Research gap and sustainable-energy relevance}
		Three gaps emerge from this comparison. First, fuzzy and crisp clustering provide complementary evidence: soft memberships represent transitional operating conditions, whereas compact partitions identify dominant states. Treating them independently prevents the forecasting layer from using their agreement and disagreement. Second, many hybrid comparisons confound methodological benefit with a richer predictor set. An information-matched reference is required to attribute improvements to operating-regime and uncertainty descriptors. Third, average error alone does not establish robustness across countries and forecast horizons; ablations, chronological validation, cross-task ranks, and paired tests are required. These gaps have direct sustainable-energy implications. More stable short-horizon solar and wind forecasts can support reserve allocation, storage dispatch, renewable curtailment reduction, and market scheduling. The present study does not quantify emissions or economic savings; instead, it evaluates the forecasting layer that can inform such downstream decisions. This distinction avoids equating predictive improvement with realized sustainability impact while preserving the operational relevance of the technology analysis.
	\section{Background Theories}
	\label{sec:Background}
	\subsection{Neutrosophic Sets}
	
	Neutrosophic set theory, introduced by Smarandache \cite{smarandache1998neutrosophy}, extends classical fuzzy set theory by representing each observation using three independent components: Truth ($T$), Indeterminacy ($I$), and Falsity ($F$). Unlike conventional fuzzy sets, which describe uncertainty using only a single membership value, neutrosophic sets distinguish between truth, indeterminacy, and falsity, thereby providing a richer representation of uncertain information. For a universe of discourse $X$, a neutrosophic set $A$ is defined as
	
	\begin{equation}
	A=\left\{\langle x,T_A(x),I_A(x),F_A(x)\rangle:x\in X\right\},
	\end{equation}
	
	where
	
	\[
	T_A(x),I_A(x),F_A(x)\in[0,1].
	\]
	
	The three components quantify the degree of truth, indeterminacy, and falsity associated with an observation, enabling a more comprehensive representation of uncertainty than conventional fuzzy approaches. Owing to this capability, neutrosophic sets have been widely applied in a wide range of fields, including image processing, pattern recognition, medical diagnosis, and intelligent decision-making systems. Their capability to represent ambiguous and inconsistent information makes them particularly suitable for renewable energy forecasting, where operational conditions frequently exhibit uncertain transitions.
		
	\subsection{Dual Clustering}
	
	Clustering is widely employed to identify hidden structures and distinct operational regimes in renewable energy data. Among the various clustering techniques, K-Means and Fuzzy C-Means (FCM) are two of the most extensively used methods because of their simplicity and computational efficiency. K-Means partitions the dataset into $K$ mutually exclusive clusters by minimizing the within-cluster sum of squared distances, thereby producing compact and well-separated clusters that represent distinct operating conditions.
	
	\begin{equation}
	J_{KM}=\sum_{i=1}^{N}\sum_{j=1}^{K}r_{ij}
	\left\|
	x_i-c_j
	\right\|^2,
	\end{equation}
	
	where $r_{ij}$ denotes the cluster assignment indicator and $c_j$ represents the centroid of the $j$-th cluster. The resulting partition provides a crisp description of the underlying data structure. In contrast, Fuzzy C-Means assigns each observation a membership degree with respect to every cluster, allowing gradual transitions between neighboring operating regimes. Its objective function is expressed as
	
	\begin{equation}
	J_{FCM}
	=
	\sum_{i=1}^{N}
	\sum_{j=1}^{K}
	u_{ij}^{m}
	\left\|
	x_i-c_j
	\right\|^2,
	\end{equation}
	
	where $u_{ij}$ denotes the membership of observation $x_i$ in cluster $j$, and $m$ is the fuzzification coefficient. Although both algorithms identify latent structures within data, they provide complementary information. K-Means produces clear and interpretable partitions, whereas FCM captures gradual transitions and overlapping operating conditions through fuzzy memberships. Consequently, combining these two clustering paradigms offers a more comprehensive representation of renewable energy data than either approach alone.
	
	\subsection{Random Forest Model}
	
	Random Forest (RF) is an ensemble learning algorithm proposed by Breiman \cite{breiman2001random}. It constructs multiple decision trees using bootstrap sampling and random feature selection, and produces predictions by averaging the outputs of individual trees. Given an ensemble of $M$ regression trees,$ 	\mathcal{H}
	=
	\{h_1,h_2,\ldots,h_M\},$
	the final prediction is obtained as
	
	\begin{equation}
	\hat{y}(X)
	=
	\frac{1}{B}
	\sum_{b=1}^{B}
	h_b(x).
	\end{equation}
		
	Random Forest is particularly suitable for renewable energy forecasting because it effectively models nonlinear relationships, is comparatively robust to overfitting and can capture nonlinear interactions with moderate parameter tuning. Furthermore, its ensemble structure naturally reduces overfitting and provides stable predictive performance across different datasets.

	\section{Proposed Dual Clustering Neutrosophic Random Forest (DCN-RF) Model}
	\label{sec:proposed_model}
	
	This section presents the proposed DCN-RF model for renewable energy forecasting. The proposed framework integrates dual clustering, neutrosophic set theory, and Random Forest learning into a unified forecasting framework designed to capture both the nonlinear dynamics of renewable energy generation and the uncertainty inherent in historical observations. 
	
	Unlike existing hybrid forecasting models, where clustering is primarily employed as a preprocessing step, the proposed DCN-RF framework fully exploits the structural information extracted from the clustering process. Specifically, Fuzzy C-Means (FCM) and K-Means are first applied independently to characterize the data from complementary perspectives. Unlike existing hybrid forecasting models in which clustering is used primarily as a preprocessing or partitioning step, the proposed DCN-RF framework explicitly incorporates clustering-derived structural information
	into the forecasting representation. Fuzzy C-Means (FCM) and K-Means are first applied independently to characterize the renewable generation series from complementary perspectives. After aligning their cluster structures,
	the FCM membership distribution and normalized K-Means proximity distribution are adaptively fused using reconstruction-error-based weights. The resulting fused membership representation is then used to construct
	Truth, Indeterminacy, and Falsity descriptors that quantify dominant-regime support, membership ambiguity, and disagreement between the two clustering
	representations, respectively. Finally, the enriched temporal-neutrosophic representation is supplied to a regime-adaptive Random Forest forecasting architecture comprising a global Random Forest predictor and membership-weighted local Random Forest experts. The local experts exploit regime-specific temporal behaviour, while validation-based confidence gating and shrinkage control the contribution of the regime-specific correction to the final forecast. The proposed methodology is organized into a series of interconnected modules, including data preprocessing, dual clustering, neutrosophic modelling, feature generation, and Random Forest forecasting. These modules collectively transform the original time series into an enriched uncertainty-aware feature space that facilitates accurate renewable energy forecasting. The model is developed for a univariate renewable generation series and is applied independently to each country source dataset. For a forecasting horizon \(h\), the objective is to estimate \(y_{t+h}\) from information available at time \(t\). The complete methodology is summarized in 	Fig.~\ref{fig:framework} and Algorithm~\ref{alg:dcn_rf}.

	\subsection{Framework Overview}
	\label{sec:framework}

	Let $Y=\{y_1,y_2,\ldots,y_N\}$ denote the historical renewable energy generation time series, where $y_t\in\mathbb{R}$ represents the observed generation at time instant $t$. The proposed framework predicts future generation using an uncertainty-aware feature representation derived from complementary clustering information. The forecasting problem is formulated as
	
	\begin{equation}
	\widehat{y}_{t+h}
	=
	f_{\mathrm{DCN-RF}}(\mathbf{z}_t),
	\qquad
	h\in\mathcal{H},
	\label{eq:forecasting_problem}
	\end{equation}
	
	where \(\widehat{y}_{t+h}\) denotes the predicted renewable power generation at forecasting horizon \(h\), \(\mathbf{z}_t\) denotes the temporal-neutrosophic predictor representation, and \(f_{\mathrm{RF}}(\cdot)\) represents the proposed regime-adaptive Random Forest forecasting architecture. The forecasting architecture combines a global Random Forest model with membership-weighted local Random Forest experts and subsequently applies validation-selected confidence gating and shrinkage to obtain the final prediction. The complete transformation of the proposed framework is summarized as
	
	\begin{equation}
	\mathbf{Y}
	\longrightarrow
	\mathbf{X}_{0}
	\longrightarrow
	\left(
	\mathbf{U}^{F},
	\mathbf{U}^{K}
	\right)
	\longrightarrow
	\mathbf{W}
	\longrightarrow
	\mathbf{N}
	\longrightarrow
	\mathbf{Z}
	\longrightarrow
	\widehat{\mathbf{Y}},
	\label{eq:framework_flow}
	\end{equation}
	
	where \(\mathbf{X}_{0}\) denotes the temporal lag-state matrix, \(\mathbf{U}^{F}\) and \(\mathbf{U}^{K}\) represent the FCM membership matrix and the K-Means proximity matrix, respectively, \(\mathbf{W}\) denotes the adaptive reconstruction-error weighting mechanism that combines the two clustering representations, \(\mathbf{N}\) represents the aggregated neutrosophic features comprising Truth, Indeterminacy, and Falsity, \(\mathbf{Z}\) is the final forecasting feature matrix formed by combining the temporal lag variables, the aggregated neutrosophic features, and the dominant cluster label, and \(\widehat{\mathbf{Y}}\) denotes the resulting renewable power generation forecasts.

	\subsection{Data Preprocessing}
	\label{sec:data_preprocessing}

	Renewable energy generation exhibits highly nonlinear and intermittent behaviour, often accompanied by missing observations, measurement noise, and variations in data scale. If these issues are not properly addressed, they can adversely affect the performance of both distance-based clustering algorithms and machine learning models. Consequently, an effective preprocessing stage is essential to ensure the subsequent learning process based on reliable and consistent information. In the proposed DCN-RF framework, the historical time series is first preprocessed to improve data quality and construct an appropriate representation for the dual clustering and forecasting stages. 
	Prior to feature construction, observations with unavailable or non-finite generation values are removed and the remaining observations are arranged chronologically. The timestamps are subsequently examined for chronological consistency before temporal lag features are constructed. The forecasting implementation assumes that the retained observations represent the ordered hourly generation sequence used to define the lagged predictors. Temporal dependence is incorporated by constructing three lag variables from the historical renewable power generation series. For each time instant \(t\), the lag variables are defined as
	
\begin{equation}
\mathbf{x}_t =
\left[
y_t,\,
y_{t-2},\,
y_{t-6},\,
y_{t-24}
\right]^{\top}.
\end{equation}

Here, $y_t$ represents the generation level observed at the forecast origin, $y_{t-2}$ captures recent short-term dependence, $y_{t-6}$ represents intra-day evolution, and $y_{t-24}$ provides a daily reference. For a forecasting horizon \(h\), the supervised learning dataset consists of input-output pairs
	\((\mathbf{x}_t,y_{t+h})\), where \(t=25,\ldots,N-h\). Consequently, the initial lag-based feature matrix can be expressed as 
	\begin{equation}
	X_0^{(h)}
	=
	\left[
	\mathbf{x}_{25},
	\mathbf{x}_{26},
	\ldots,
	\mathbf{x}_{N-h}
	\right]^{\top}.
	\end{equation}
Unlike the final predictor matrix employed by the proposed forecasting framework, \(\mathbf{X}_{0}^{(h)}\) contains only temporal information extracted from historical renewable generation. In the subsequent stages, this representation is enriched with operating-regime descriptors and uncertainty-aware neutrosophic features derived from the proposed adaptive dual-clustering framework, yielding a more informative feature space for renewable energy forecasting.
	
The samples are divided chronologically into mutually exclusive training, validation, and testing subsets. The training subset is used to construct the clustering models, estimate the adaptive neutrosophic representation, and train the Random Forest predictor. The validation subset is employed to assess the intermediate forecasting performance during model development, whereas the testing subset is reserved exclusively for the final performance evaluation. This chronological partition preserves the temporal ordering of the renewable power generation series and prevents future observations from influencing the model development process. Consequently, the preprocessing stage transforms the original renewable power generation series into the temporal predictor matrix $\mathcal{P}(Y)$ which serves as the input to the subsequent dual clustering module.
	
	\begin{equation}
	\mathcal{P}(Y)
	=
	\mathbf{X}_0,
	\end{equation}

		\subsection{Dual Clustering}
	\label{sec:dual_clustering}
	
	Renewable power generation exhibits highly nonlinear and time-varying behaviour owing to continuously changing meteorological conditions. Consequently, the historical observations contain both gradual transitions between neighbouring operating conditions and well-defined generation regimes. A single clustering algorithm is generally unable to capture these complementary characteristics simultaneously. To address this limitation, the proposed framework employs a dual clustering strategy that combines Fuzzy C-Means (FCM) clustering \cite{bezdek1984fcm} and K-Means clustering \cite{macqueen1967some}. FCM represents gradual transitions through fuzzy memberships, whereas K-Means provides crisp partitions that identify the dominant operating regimes. These complementary clustering results subsequently serve as the basis for constructing the uncertainty-aware neutrosophic representation. Let
	
	\begin{equation}
	Y
	=
	\{y_1,y_2,\ldots,y_N\},
	\label{eq:clustering_series}
	\end{equation}
	
	denote the renewable power generation observations used in the clustering stage. The objective of the dual clustering module is to extract complementary structural information describing both gradual regime transitions and dominant operating states from the same historical generation series.

	\subsubsection{Fuzzy C-Means Clustering}
	
	Fuzzy C-Means (FCM) partitions the renewable generation observations into multiple operating regimes by assigning each observation a degree of membership to every cluster rather than enforcing mutually exclusive assignments. This soft partitioning enables FCM to naturally represent gradual transitions between neighbouring operating regimes, which are commonly observed in renewable power generation because of continuously changing meteorological conditions. Given the number of clusters \(K\), FCM estimates the membership matrix and cluster centroids by minimizing the objective function
	
	\begin{equation}
	J_{\mathrm{FCM}}
	=
	\sum_{i=1}^{N}
	\sum_{k=1}^{K}
	\left(u_{ik}^{F}\right)^m
	\left(
	y_i-v_k^{F}
	\right)^2,
	\label{eq:fcm}
	\end{equation}
	
	where \(u_{ik}^{F}\) denotes the membership degree of observation \(y_i\) in the \(k\)-th cluster, \(v_k^{F}\) is the corresponding cluster centroid, and \(m>1\) is the fuzzification coefficient controlling the degree of cluster overlap. During optimization, the memberships are constrained to lie within the interval \([0,1]\) and are normalized so that the memberships associated with each observation sum to one. The cluster centroids and membership values are updated iteratively until convergence, yielding the fuzzy partition of the renewable generation series. The final output of the FCM algorithm is the membership matrix
	
	\begin{equation}
	\mathbf{U}^{F}
	=
	\left[
	u_{ik}^{F}
	\right]_{N\times K},
	\label{eq:fcm_membership_matrix}
	\end{equation}
	
	which quantifies the degree to which every renewable generation observation belongs to each operating regime. These fuzzy memberships provide the primary source of transition information used by the subsequent adaptive dual-clustering framework.

\subsubsection{K-Means Clustering}

While FCM provides a soft representation of gradual transitions
among operating regimes, K-Means provides a complementary crisp
partition that emphasizes compact and well-separated operating
states. Therefore, K-Means is additionally employed to capture
structural information that is complementary to the fuzzy regime
representation. The K-Means objective function is

\begin{equation}
J_{\mathrm{KM}}
=
\sum_{i=1}^{N}
\sum_{k=1}^{K}
r_{ik}
\left(
y_i-c_k
\right)^2,
\label{eq:kmeans}
\end{equation}

where $c_k$ denotes the centroid of cluster $k$, and

\[
r_{ik}
\in
\{0,1\},
\qquad
\sum_{k=1}^{K}
r_{ik}
=
1,
\]

indicates that each observation belongs exclusively to one cluster.
For fusion with FCM, crisp K-Means assignments are converted into a simplex-valued proximity distribution rather than interpreted as probabilities.

\begin{definition}[Normalized K-Means proximity]
	For squared distance $d_{ik}^{2}=(y_i-c_k)^2$ and numerical constant $\varepsilon>0$, the proximity of observation $i$ to K-Means regime $k$ is
	\begin{equation}
	u_{ik}^{K}=\frac{(d_{ik}^{2}+\varepsilon)^{-1}}
	{\sum_{\ell=1}^{K}(d_{i\ell}^{2}+\varepsilon)^{-1}}.
	\label{eq:kmeans_proximity}
	\end{equation}
	Thus, $u_{ik}^{K}\in(0,1)$ and $\sum_{k=1}^{K}u_{ik}^{K}=1$. These quantities are normalized distance-based regime evidence and are not calibrated posterior probabilities.
\end{definition}

Because cluster indices are label-arbitrary, K-Means regimes are aligned with FCM regimes before fusion. Let $\pi$ be the permutation minimizing centroid discrepancy,
\begin{equation}
\pi^{\star}=\argmin_{\pi\in\mathcal{S}_{K}}
\sum_{k=1}^{K}\left(v_k^{F}-c_{\pi(k)}\right)^2,
\label{eq:cluster_alignment}
\end{equation}
where $\mathcal{S}_{K}$ is the set of permutations of $\{1,\ldots,K\}$. The columns of $\mathbf U^{K}$ and the K-Means centroids are reordered according to $\pi^{\star}$. Without this step, the disagreement descriptor could measure label permutation rather than structural disagreement. The resulting K-Means proximity matrix is denoted by $\mathbf U^{K}$.

\begin{equation}
\mathbf{U}^{K}
=
\left[
u_{ik}^{K}
\right]_{N\times K},
\label{eq:kmeans_membership_matrix}
\end{equation}

\subsection{Adaptive Neutrosophic Feature Construction}
\label{sec:adaptive_neutrosophic}

\begin{figure}[!htbp]
	\centering
	\includegraphics[width=\linewidth]{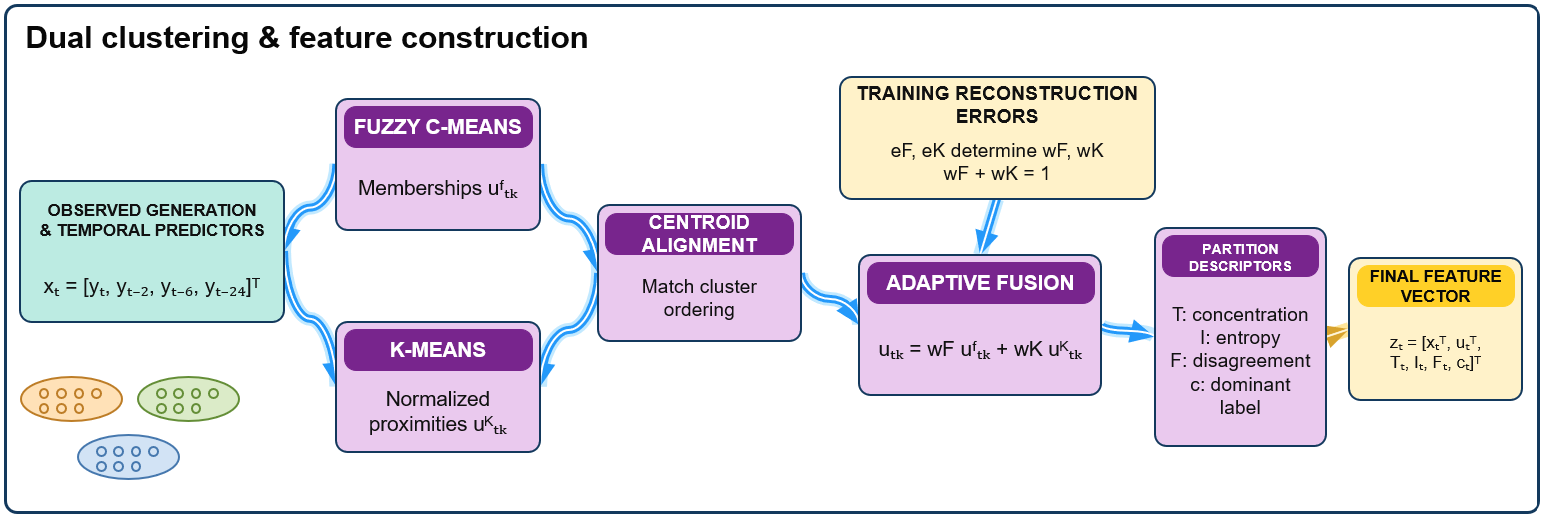}
	\caption{Dual clustering and feature construction. Centroid alignment matches the fuzzy C-means memberships to the normalized K-means proximities. Reconstruction errors estimated from the training data determine the fusion weights. The final predictor vector combines temporal predictors, fused memberships, Truth ($T$), Indeterminacy ($I$), Falsity ($F$), and the dominant regime label.}
	\label{fig:feature_construction}
\end{figure}

Figure~\ref{fig:feature_construction} summarizes the construction of the temporal-neutrosophic predictor vector.

The dual-clustering framework described in the previous subsection provides two complementary representations of renewable power generation through the FCM membership matrix \(\mathbf{U}^{F}\) and the normalized K-Means proximity matrix \(\mathbf{U}^{K}\). While FCM effectively captures gradual transitions between neighbouring operating regimes, K-Means identifies compact and well-separated operating regions. Since these representations describe the same observations from different perspectives, combining them provides a more informative characterization of renewable generation than using either clustering method individually. Rather than assigning fixed fusion coefficients, the proposed framework determines the contribution of each clustering representation adaptively according to its ability to preserve the structural characteristics of the historical renewable generation series. The basic intuition is straightforward: a clustering representation that reconstructs the historical observations more accurately should contribute more strongly to the subsequent neutrosophic feature construction. Consequently, the proposed framework avoids manually selected weighting parameters while naturally adapting to renewable energy datasets with different operating characteristics.

\textbf{Step 1: Reconstruction-based evaluation.}
For each renewable generation observation \(y_i\), the FCM and K-Means algorithms provide the membership vectors \(\mathbf{u}_i^{F}\) and \(\mathbf{u}_i^{K}\), respectively. These vectors were obtained in the previous subsection and contain the degree to which the observation belongs to each operating regime. Although the FCM memberships describe fuzzy transition behaviour and the K-Means proximities represent crisp structural information, both are expressed in a common normalized form, allowing them to be fused directly.

Before combining the two clustering representations, their ability to preserve the historical renewable generation series is evaluated independently. For each observation, the reconstructed renewable generation is computed as a weighted combination of the corresponding cluster centroids,

\begin{equation}
\widehat{y}_{i}^{F}
=
\sum_{k=1}^{K}
u_{ik}^{F}v_{k}^{F},
\qquad
\widehat{y}_{i}^{K}
=
\sum_{k=1}^{K}
u_{ik}^{K}c_{k},
\label{eq:reconstruction}
\end{equation}

where \(v_k^{F}\) and \(c_k\) denote the centroids obtained from FCM and K-Means, respectively. The reconstruction quality of each clustering representation is subsequently assessed using the mean squared reconstruction error over the training subset. A smaller reconstruction error indicates that the corresponding clustering representation preserves the underlying structure of the renewable generation series more accurately and should therefore receive a greater contribution during feature construction. 

\textbf{Step 2: Adaptive reconstruction-error weighting.}
Rather than assigning equal importance to the two clustering representations, the proposed framework determines their relative contributions using inverse reconstruction-error weighting. Consequently, the clustering representation exhibiting superior reconstruction capability receives a larger contribution during feature construction. The adaptive fusion weights are computed as

\begin{equation}
w_{F}
=
\frac{e_{F}^{-1}}
{e_{F}^{-1}+e_{K}^{-1}},
\qquad
w_{K}
=
\frac{e_{K}^{-1}}
{e_{F}^{-1}+e_{K}^{-1}},
\label{eq:adaptive_weights}
\end{equation}

where \(e_F\) and \(e_K\) denote the reconstruction errors of the FCM and K-Means representations, respectively. Since the weights are normalized, they satisfy \(w_F+w_K=1\), ensuring that both clustering methods contribute to the final representation while allowing the more reliable representation to receive greater emphasis. For example, assume the reconstruction errors obtained on the training subset are \(e_F=16\) and \(e_K=25\). Using (\ref{eq:adaptive_weights}) yields \(w_F=0.61\) and \(w_K=0.39\). Consequently, the FCM representation contributes more strongly because it reconstructs the historical renewable generation series more accurately. Since these weights are estimated exclusively from the training subset, neither the validation nor the testing data influences the feature construction process, thereby preventing information leakage.

\textbf{Step 3: Adaptive membership aggregation.}
Using the adaptive fusion weights, the complementary clustering representations are combined to produce a unified membership matrix,

\begin{equation}
\mathbf{U}
=
\left[
u_{ik}
\right]_{N\times K},
\qquad
u_{ik}
=
w_{F}u_{ik}^{F}
+
w_{K}u_{ik}^{K},
\label{eq:aggregated_membership}
\end{equation}

where \(u_{ik}\) denotes the aggregated membership of observation \(i\) in the \(k\)-th operating regime. Unlike the individual FCM or K-Means representations, the aggregated memberships simultaneously preserve fuzzy transition behaviour and dominant operating regimes, thereby providing a richer structural description of renewable power generation. To illustrate the aggregation process, suppose an observation has FCM memberships
\([0.70,\,0.20,\,0.10]\) and normalized K-Means proximities
\([0.80,\,0.15,\,0.05]\). Using the adaptive weights obtained above (\(w_F=0.61\) and \(w_K=0.39\)), the fused memberships become approximately

\[
[0.74,\;0.18,\;0.08].
\]

\textbf{Step 4: Construction of the Temporal-Neutrosophic Feature Representation.}

After aligning the FCM and K-Means cluster structures, their membership representations are combined using the adaptive reconstruction-error weights. For observation \(i\), the fused membership of operating regime \(k\) is defined as

\begin{equation}
u_{ik}
=
w_F u_{ik}^{F}
+
w_K u_{ik}^{K},
\qquad
\sum_{k=1}^{K} u_{ik}=1,
\label{eq:fused_membership_corrected}
\end{equation}

where \(u_{ik}^{F}\) and \(u_{ik}^{K}\) denote the aligned FCM and K-Means memberships, respectively, and \(w_F+w_K=1\). The fused distribution therefore preserves the gradual regime transitions identified by FCM while incorporating the structural information provided by K-Means. Three non-degenerate descriptors are subsequently extracted from the fused and aligned membership representations. The Truth component measures the support associated with the dominant operating regime and is defined as

\begin{equation}
T_i
=
\max_{1\leq k\leq K} u_{ik}.
\label{eq:truth_corrected}
\end{equation}

Accordingly, larger values of \(T_i\) indicate that one operating regime clearly dominates the observation, whereas smaller values indicate weaker regime confidence. The Indeterminacy component measures the ambiguity of the complete fused membership distribution using normalized entropy,

\begin{equation}
I_i
=
-\frac{1}{\log K}
\sum_{k=1}^{K}
u_{ik}
\log\left(u_{ik}+\varepsilon\right),
\label{eq:indeterminacy_corrected}
\end{equation}

where \(\varepsilon>0\) is a small constant introduced for numerical stability. This quantity approaches zero when the membership distribution is highly concentrated in a single regime and approaches one when the evidence is distributed uniformly across the \(K\) regimes. The Falsity component is defined from the disagreement between the aligned FCM and K-Means membership representations,

\begin{equation}
F_i
=
\frac{1}{2}
\sum_{k=1}^{K}
\left|
u_{ik}^{F}
-
u_{ik}^{K}
\right|.
\label{eq:falsity_corrected}
\end{equation}

Thus, \(F_i=0\) when the two clustering paradigms provide identical regime evidence and increases as their membership distributions diverge. The dominant operating regime is also retained as

\begin{equation}
c_i
=
\arg\max_{1\leq k\leq K}u_{ik},
\label{eq:dominant_cluster_corrected}
\end{equation}

where \(c_i\) is treated strictly as a nominal factor rather than as an ordinal numerical variable. For forecasting at origin \(t\), the common observable information set used by the conventional RF and SVM benchmarks is

\begin{equation}
\mathcal{I}_t
=
\left\{
y_t,\,
y_{t-2},\,
y_{t-6},\,
y_{t-24}
\right\}.
\label{eq:common_information_set}
\end{equation}

The proposed DCN-RF model augments this common temporal information with the neutrosophic descriptors, the nominal operating regime, and the complete fused membership vector. Its final predictor vector is therefore

\begin{equation}
\mathbf{z}_t =
\left[
y_t,\,
y_{t-2},\,
y_{t-6},\,
y_{t-24},\,
u_{t1},\ldots,u_{tK},\,
T_t,\,
I_t,\,
F_t,\,
c_t
\right]^{\top},
\label{eq:dcnrf_predictor}
\end{equation}

where $u_{t1},\ldots,u_{tK}$ denote the complete fused
dual-clustering membership distribution obtained from the adaptively weighted and aligned FCM and K-Means representations. These fused memberships preserve regime-specific structural information, whereas $T_t$, $I_t$, and $F_t$ summarize dominant-regime confidence, membership ambiguity, and disagreement between the two clustering representations, respectively. The dominant regime $c_t$ is treated
as a categorical variable. This construction ensures that the proposed model combines identical observable temporal information with additional uncertainty-aware structural descriptors derived from the adaptive dual-clustering process. Consequently, any forecasting improvement relative to the conventional RF benchmark can be attributed to the added clustering and neutrosophic information rather than to an unequal temporal information set.

\begin{proposition}[Validity and non-redundancy]
	Assume that $\mathbf u_i^{F}$ and $\mathbf u_i^{K}$ lie on the probability simplex and that $w_F,w_K\geq0$ with $w_F+w_K=1$. Then the fused vector $\mathbf u_i$ also lies on the simplex, and
	\begin{equation}
	T_i\in[1/K,1],\qquad I_i\in[0,1],\qquad F_i\in[0,1].
	\end{equation}
	In general, none of $T_i$, $I_i$, and $F_i$ is an algebraic complement of another.
\end{proposition}
\begin{proof}
	Convexity gives $u_{ik}\geq0$ and $\sum_k u_{ik}=w_F+w_K=1$. Hence the largest component lies in $[1/K,1]$. Normalized Shannon entropy lies in $[0,1]$ on the simplex. The total-variation distance between two simplex vectors, used in $F_i$, is also bounded by zero and one. Finally, $T_i$ depends on the largest fused component, $I_i$ on the complete fused distribution, and $F_i$ on the distance between the source partitions; no complement relation follows without additional restrictive assumptions.
\end{proof}

\subsection{Regime-Adaptive Random Forest Forecasting and aggregation}

\begin{figure}[!htbp]
	\centering
	\includegraphics[width=\linewidth]{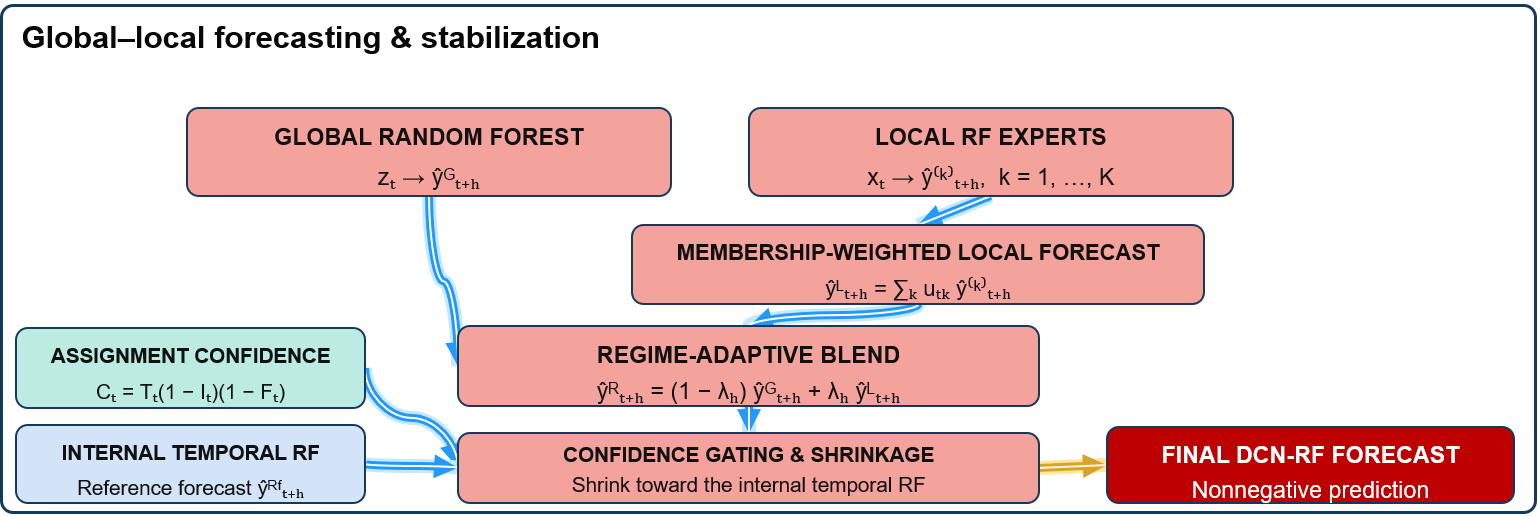}
	\caption{Forecast aggregation and stabilization. Fused regime memberships weight the local Random Forest forecasts, which are then blended with the global forecast. Confidence gating and shrinkage toward the internal temporal Random Forest stabilize the final nonnegative prediction.}
	\label{fig:forecast_aggregation}
\end{figure}

Figure~\ref{fig:forecast_aggregation} shows how the global and local forecasts are combined and stabilized.

After constructing the temporal-neutrosophic representation, forecasting is performed using a regime-adaptive Random Forest architecture. Rather than relying exclusively on a single global predictor, the proposed implementation combines a global Random Forest with a collection of local Random Forest experts associated with the operating regimes extracted by the dual-clustering stage. For forecast horizon $h$, let

\begin{equation}
\widehat{y}_{t+h}^{(G)} = f_G(\mathbf{z}_t)
\end{equation}

denote the prediction generated by the global Random Forest using the complete temporal-neutrosophic predictor vector $\mathbf{z}_t$. The global model therefore incorporates the common temporal predictors, fused regime memberships, Truth, Indeterminacy, Falsity, and the dominant operating regime. To capture regime-specific temporal behaviour, $K$ local Random Forest experts are additionally estimated. For regime $k$, the local model is fitted using the common temporal predictor vector

\begin{equation}
\mathbf{x}_t =
\left[
y_t,\,
y_{t-2},\,
y_{t-6},\,
y_{t-24}
\right]^{\top},
\end{equation}

with observation-specific training weights determined by the fused membership $u_{tk}$. The resulting local prediction is denoted by

\begin{equation}
\widehat{y}_{t+h}^{(k)} = f_k(\mathbf{x}_t).
\end{equation}

The local forecasts are aggregated using the fused dual-clustering memberships:

\begin{equation}
\widehat{y}_{t+h}^{(L)}
=
\sum_{k=1}^{K}
u_{tk}\widehat{y}_{t+h}^{(k)}.
\end{equation}

The global and local forecasts are then combined through a regime-adaptation coefficient $\lambda_h$:

\begin{equation}
\widehat{y}_{t+h}^{(R)}
=
(1-\lambda_h)\widehat{y}_{t+h}^{(G)}
+
\lambda_h\widehat{y}_{t+h}^{(L)}.
\end{equation}

To prevent uncertain regime assignments from introducing unstable corrections, the contribution of the regime-adaptive component is modulated using the neutrosophic confidence information. An observation-specific confidence score is constructed from Truth, Indeterminacy, and Falsity as

\begin{equation}
C_t
=
T_t(1-I_t)(1-F_t).
\end{equation}

A confidence-gating transformation controlled by a validation-selected power parameter determines the extent to which the regime-specific correction is retained. In addition, shrinkage toward an information-matched Random Forest reference prediction is employed to stabilize forecasts when the regime-adaptive correction does not provide sufficiently reliable improvement. The regime-adaptation coefficient, confidence-power parameter, and shrinkage coefficient are selected using the chronological validation data. Candidate corrections are retained only when they provide a meaningful improvement in validation RMSE while maintaining stable performance across chronological validation blocks. This conservative validation mechanism prevents the proposed architecture from accepting regime-specific corrections that improve aggregate validation error at the expense of substantial deterioration during individual temporal periods. Consequently, the final DCN-RF forecast combines global nonlinear learning, regime-specific local learning, clustering-derived uncertainty information, and validation-based stabilization within a unified forecasting architecture.

\begin{figure}[!htbp]
	\centering
	\includegraphics[width=\linewidth]{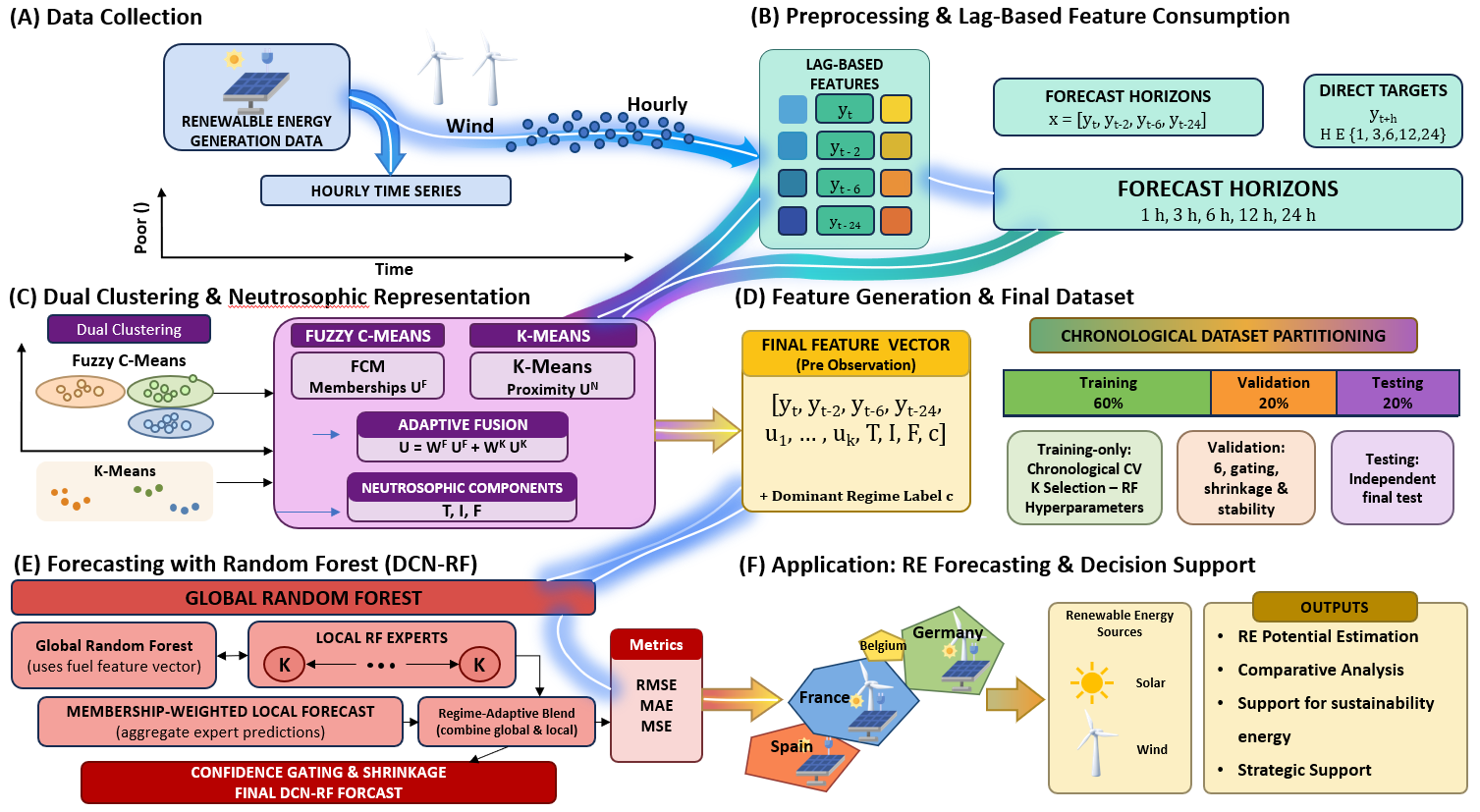}
	\caption{Overall architecture of the proposed Dual Clustering Neutrosophic Random Forest model.}
	\label{fig:framework}
\end{figure}

\subsection{Hourly Forecast Evaluation}
\label{sec:forecast_evaluation}

The final DCN-RF model generates renewable power generation forecasts for the complete training, validation, and testing periods using the temporal-neutrosophic predictor representation developed in the previous subsections. Forecasting performance is subsequently evaluated at the hourly level in order to assess the practical applicability of the proposed framework for operational power system planning. Hourly forecasting performance is evaluated using direct multi-horizon forecasting for $h\in\{1,3,6,12,24\}$ hours. For each forecast horizon $h$, the supervised target is defined as $y_{t+h}$, while the predictor vector is constructed exclusively from information available at forecast origin $t$. A separate horizon-specific forecasting model is therefore estimated for each $h$, and performance is evaluated over the corresponding aligned observations of the independent testing subset. This design enables the degradation of forecasting accuracy with increasing prediction horizon to be assessed without
recursive propagation of intermediate forecast errors. These evaluation windows represent progressively longer forecasting intervals and provide insight into the ability of the proposed framework to maintain predictive accuracy over different operational time scales. 

\begin{algorithm}[t]
	\scriptsize
	\caption{Dual Clustering Neutrosophic Random Forest (DCN-RF)}
	\label{alg:dcn_rf}
	\SetKwInOut{Input}{Input}
	\SetKwInOut{Output}{Output}
	\SetInd{0.25em}{0.55em}
	\SetAlgoInsideSkip{0pt}
	\DontPrintSemicolon
	
	\Input{$\{y_t\}_{t=1}^{N}$; horizons $\mathcal H=\{1,3,6,12,24\}$;
		lags $\mathcal L=\{0,2,6,24\}$; candidate clusters
		$\mathcal K=\{2,\ldots,6\}$; fuzzifier $m$; RF search space
		$\Theta_{\mathrm{RF}}$}
	\Output{Test forecasts $\widehat y_{t+h}$ and evaluation metrics}
	
	\ForEach{$h\in\mathcal H$}{
		\tcp{Stage 1: Temporal construction}
		Construct $\mathbf{x}_t=[y_t,y_{t-2},y_{t-6},y_{t-24}]^{\top}$
		with target $y_{t+h}$; remove incomplete pairs\;
		Split chronologically into 60\% training, 20\% validation, and
		20\% testing subsets\;
		
		\tcp{Stage 2: Complementary clustering}
		Select $K\in\mathcal K$ by training-only chronological
		cross-validation\;
		Fit FCM and K-Means on the training subset and align their regimes\;
		Obtain FCM memberships $\mathbf{u}_t^{F}$ and normalized K-Means
		proximities $\mathbf{u}_t^{K}$\;
		
		\tcp{Stage 3: Adaptive fusion}
		Compute training reconstruction errors $e_F$ and $e_K$\;
		Set
		$w_F=(e_F+\varepsilon)^{-1}/D$ and
		$w_K=(e_K+\varepsilon)^{-1}/D$, where
		$D=(e_F+\varepsilon)^{-1}+(e_K+\varepsilon)^{-1}$\;
		Compute $u_{tk}=w_Fu_{tk}^{F}+w_Ku_{tk}^{K}$,
		$k=1,\ldots,K$\;
		
		\tcp{Stage 4: Neutrosophic representation}
		Compute $T_t=\max_k u_{tk}$,
		$I_t=-(\log K)^{-1}\sum_k u_{tk}\log(u_{tk}+\varepsilon)$,
		and $F_t=\frac{1}{2}\sum_k|u_{tk}^{F}-u_{tk}^{K}|$\;
		Set $c_t=\arg\max_k u_{tk}$ and treat $c_t$ as categorical\;
		Form
		$\mathbf z_t=[\mathbf x_t^{\top},\mathbf u_t^{\top},
		T_t,I_t,F_t,c_t]^{\top}$\;
		
		\tcp{Stage 5: Regime-adaptive RF forecasting}
		Select $\Theta_{\mathrm{RF}}$ by training-only chronological
		cross-validation\;
		Fit the global RF on $\mathbf z_t$ and local RF experts on
		$\mathbf x_t$ using weights $u_{tk}$\;
		Aggregate local forecasts and select the regime weight, confidence
		power, and shrinkage coefficient on the validation subset\;
		Refit on training$+$validation and predict the untouched test subset\;
		
		\tcp{Stage 6: Benchmarking and assessment}
		Evaluate DCN-RF, RF, FCM-RF, KMC-RF, SVM, persistence, and
		time-series benchmarks under the same chronological design\;
		Compute test RMSE, MAE, and MSE for horizon $h$\;
	}
	
	\Return{$\{\widehat y_{t+h},\mathrm{RMSE}_h,
		\mathrm{MAE}_h,\mathrm{MSE}_h:h\in\mathcal H\}$}\;
\end{algorithm}

\section{Experimental Results and Discussion}
\label{sec:results}

This section presents a comprehensive experimental evaluation of the proposed Dual Clustering Neutrosophic Random Forest (DCN-RF) framework for renewable power generation forecasting. The experiments employ large-scale real-world solar photovoltaic and wind power generation datasets collected from four European countries, namely Belgium, France, Germany, and Spain. The proposed approach is compared with widely used statistical and machine-learning forecasting models under a common experimental protocol to ensure fair and unbiased performance assessment.

The experimental study is organized as follows. Section~\ref{sec:experimental_setup} introduces the datasets, benchmark models, evaluation metrics, and implementation settings. Sections~\ref{sec:clustering_results}--\ref{sec:discussion} present the clustering analysis and source-specific forecasting results for solar and wind power generation. Section 4.5 examines multi-horizon robustness and forecast calibration, Section 4.6 presents comparative ranking results, and Section 4.7 reports the Diebold–Mariano statistical comparisons. The final subsection discusses the principal findings and their implications.

\subsection{Experimental Setup}
\label{sec:experimental_setup}

A unified experimental protocol was adopted to provide a rigorous and reproducible evaluation of the proposed forecasting framework. All competing models were trained and evaluated using identical datasets, chronological data partitions, forecasting horizons, and performance metrics. Consequently, any observed differences in forecasting accuracy can be attributed to the forecasting methodology rather than inconsistencies in data preparation or experimental settings. The experimental design addresses two research questions. First, can the proposed dual clustering and neutrosophic representation improve the predictive capability of conventional machine-learning models for renewable power generation forecasting? Second, does the extracted uncertainty information remain effective across different renewable energy sources and countries exhibiting substantially different generation characteristics?
\subsubsection{Power-generation datasets}
\label{subsubsec:datasets}

The experimental evaluation uses hourly solar photovoltaic (PV) and wind-power generation data obtained from the publicly available Open Power System Data (OPSD) platform \cite{opsd2020timeseries}. Belgium (BE), France (FR), Germany (DE), and Spain (ES) were selected to represent heterogeneous climatic conditions and renewable-generation characteristics. The two generation sources for each country define eight forecasting datasets. Solar generation exhibits pronounced diurnal and seasonal patterns, whereas wind generation is characterized by greater volatility and irregular ramps, enabling evaluation under contrasting temporal dynamics. The common observation period extends from
\texttt{2019-01-01T00:00:00+0100} to
\texttt{2020-10-01T01:00:00+0200}, providing approximately 21 months of hourly data. The CET/CEST timestamps and their UTC offsets were retained to handle daylight-saving-time transitions correctly. Before modelling, the data were chronologically ordered and checked for missing values, duplicated timestamps, irregular intervals, and non-finite observations.

Although historical, this versioned OPSD snapshot provides synchronized, harmonized, and reproducible cross-country data containing repeated seasonal cycles, generation ramps, and diverse operating regimes. It is therefore used as a controlled methodological benchmark rather than as a representation of the 2026 European power system. The results support comparative model assessment under an identical leakage-free forecasting design; validation using more recent data remains necessary before operational deployment. 

\subsubsection{Benchmark Forecasting Models}

The forecasting performance of the proposed DCN-RF framework was evaluated against eight established benchmark models representing persistence-based, statistical, machine-learning, and additive forecasting approaches. These include Naïve Forecasting, Seasonal Naïve Forecasting, Exponential Smoothing (ETS), ARIMA, SARIMA, Prophet, Support Vector Machine (SVM), and conventional Random Forest (RF). This benchmark set provides a broad comparison across commonly used forecasting paradigms for renewable power generation. To ensure a fair comparison between the machine-learning models, the conventional RF and SVM benchmarks use the same observable temporal information available to DCN-RF at forecast origin \(t\),

\begin{equation}
\mathcal{I}_t
=
\left\{
y_t,\,
y_{t-2},\,
y_{t-6},\,
y_{t-24}
\right\}.
\label{eq:benchmark_information_set}
\end{equation}

The proposed DCN-RF model augments this common temporal information with the fused membership vector $\mathbf{u}_t =
[u_{t1},\ldots,u_{tK}]^\top$, the neutrosophic descriptors
$T_t$, $I_t$, and $F_t$, and the categorical dominant operating
regime $c_t$. Consequently, the comparison with conventional RF directly evaluates whether the proposed dual-clustering neutrosophic representation provides additional predictive information beyond the common temporal predictors. In addition, FCM-RF and KMC-RF are evaluated separately as forecasting ablations to determine whether the complete DCN-RF representation provides predictive benefits beyond either clustering component individually.

\subsubsection{Performance Evaluation Metrics}

Forecasting performance was evaluated using three standard error measures: Root Mean Squared Error (RMSE), Mean Absolute Error (MAE), and Mean Squared Error (MSE). These complementary metrics quantify average prediction error from different perspectives and are widely adopted in renewable power generation forecasting studies. Lower values of RMSE, MAE, and MSE indicate superior forecasting performance. The evaluation metrics are defined as

\begin{equation}
RMSE=
\sqrt{
	\frac{1}{N}
	\sum_{i=1}^{N}
	(y_i-\hat{y}_i)^2
},
\end{equation}

\begin{equation}
MAE=
\frac{1}{N}
\sum_{i=1}^{N}
|y_i-\hat{y}_i|,
\end{equation}

\begin{equation}
MSE=
\frac{1}{N}
\sum_{i=1}^{N}
(y_i-\hat{y}_i)^2.
\end{equation}

where $y_i$ and $\hat{y}_i$ denote the observed and predicted renewable energy generation at time instant $i$, respectively.
\subsubsection{Experimental Protocol}
\label{sec:experimental_protocol}

All forecasting models were evaluated using a common chronological protocol. Each of the eight renewable energy datasets, comprising solar and wind power generation from Belgium, France, Germany, and Spain, was divided into 60\% training, 20\% validation, and 20\% testing subsets. Temporal ordering was strictly preserved to prevent future information from entering model development, while the testing subset remained unseen until the final evaluation. For DCN-RF, FCM and K-Means clustering, cluster alignment, reconstruction-error-based fusion weights, and the resulting Truth (\(T_t\)), Indeterminacy (\(I_t\)), and Falsity (\(F_t\)) descriptors were derived without using the testing data. At forecast origin \(t\), the common temporal information set for the information-matched RF and SVM benchmarks was
\[
\mathcal{I}_t=
\{y_t,y_{t-2},y_{t-6},y_{t-24}\},
\]
whereas DCN-RF augments this common temporal information with the complete fused dual-clustering membership vector
\[
\mathbf{u}_t = [u_{t1}, \ldots, u_{tK}]^\top,
\]
the Truth \(T_t\), entropy-based Indeterminacy \(I_t\), disagreement-based Falsity \(F_t\), and the categorical dominant operating regime \(c_t\). These enriched predictors are used by the global Random Forest component of DCN-RF, while the local regime experts use the common temporal predictors with the corresponding fused memberships as observation-specific training weights.

Model development was conducted without using the independent testing subset. For each forecasting horizon, the number of clusters K and the Random Forest hyperparameters were selected using expanding-window chronological
cross-validation performed exclusively within the training subset. The resulting clustering models and adaptive fusion representation were subsequently applied to the validation subset without re-estimating their parameters. The validation subset was then used to select the regime-adaptation coefficient, confidence-gating parameter, and shrinkage coefficient of DCN-RF and to assess the temporal stability of candidate regime-specific corrections. After all model selection decisions had been fixed, the forecasting components were refitted on the combined training and validation development sample using the selected configurations. The independent testing subset was then used exclusively for final out-of-sample evaluation. Direct forecasts were generated separately for $h\in\{1,3,6,12,24\}$ hours. The experimental configuration and dataset characteristics are summarized in Tables~\ref{tab:experimental_setup} and~\ref{tab:dataset_characteristics}, respectively, and the workflow is shown in Fig.~\ref{fig:framework}.

\begin{table*}[htbp]
	\centering
	\caption{Summary of the experimental configuration adopted for evaluating the proposed DCN-RF framework.}
	\label{tab:experimental_setup}
	\renewcommand{\arraystretch}{1.25}
	\begin{tabular}{p{4.2cm}p{11.8cm}}
		\hline
		\textbf{Experimental Component} & \textbf{Description} \\
		\hline
		
		Datasets &
		Eight real-world renewable power generation datasets comprising four solar photovoltaic and four wind power generation datasets. \\
		
		Countries &
		Belgium (BE), France (FR), Germany (DE), and Spain (ES). \\
		
		Renewable Power Sources &
		Solar photovoltaic power generation and wind power generation. \\
		
		Data Resolution &
		Hourly renewable power generation observations. \\
		
		Forecasting Task &
		Direct multi-horizon renewable power generation forecasting at $h\in\{1,3,6,12,24\}$ hours using information available at forecast origin $t$. \\
		
		Training Strategy &
		Chronological data partitioning to preserve temporal dependency and prevent information leakage. \\
		
		Training Set &
		60\% of the horizon-specific supervised observations used for cluster-number
		selection, clustering-model estimation, adaptive fusion-weight estimation,
		and chronological cross-validation of Random Forest hyperparameters. \\
		
		Validation Set &
		20\% of the horizon-specific observations used for selection of the DCN-RF regime-adaptation, confidence-gating, and shrinkage parameters and
		for assessment of validation stability. After all model-selection decisions are fixed, the training and validation subsets form the development sample
		used to refit the final forecasting components. \\
		
		Testing Set &
		20\% of the complete dataset reserved exclusively for out-of-sample forecasting performance evaluation. \\
		
		Input Features &
		Common fair information set 		$\{y_t,y_{t-2},y_{t-6},y_{t-24}\}$;
		DCN-RF additionally uses the complete fused dual-clustering membership vector $\mathbf{u}_t$, Truth, entropy-based Indeterminacy, disagreement-based Falsity, and the categorical dominant operating regime. \\
		
		Dual Clustering Methods &
		Fuzzy C-Means (FCM) and K-Means clustering. \\
		
		Uncertainty Representation &
		Truth ($T$), Indeterminacy ($I$), and Falsity ($F$) generated through adaptive reconstruction-error weighting of the complementary FCM and K-Means clustering representations. \\
		
		Forecasting Engine &
		Regime-adaptive Random Forest ensemble combining a global RF with temporal-neutrosophic representation and membership-weighted local RF experts, using validation-based aggregation, confidence gating, and shrinkage toward an information-matched RF reference. \\
		
		Benchmark and Ablation Models &
		Na\"ive, Seasonal Na\"ive, ETS, ARIMA, SARIMA, Prophet, SVM, RF-Benchmark, FCM-RF, and KMC-RF. \\
		
		Performance Metrics &
		Root Mean Squared Error (RMSE), Mean Absolute Error (MAE), and Mean Squared Error (MSE). \\
		
		Implementation & FCM fuzzification coefficient $m=2$; candidate cluster numbers
		$K\in\{2,\ldots,6\}$; cluster number and Random Forest hyperparameters
		selected through training-only expanding-window chronological
		cross-validation; DCN-RF aggregation and stabilization parameters selected
		using the chronological validation subset; random seed 42; chronological
		60\%/20\%/20\% training/validation/testing partitions; and paired
		Diebold-Mariano tests on temporally aligned test errors with Holm correction.
		\\
		
		\hline
	\end{tabular}
\end{table*}

\begin{table*}[htbp]
	\centering
	\caption{Characteristics of the renewable energy datasets used for experimental evaluation.}
	\label{tab:dataset_characteristics}
	\renewcommand{\arraystretch}{1.25}
	
	\begin{tabular}{lcccccc}
		\hline
		\textbf{Dataset} &
		\textbf{Country} &
		\textbf{Energy Source} &
		\textbf{Training} &
		\textbf{Validation} &
		\textbf{Testing} &
		\textbf{Total Samples} \\
		\hline
		
		BE-Solar &
		Belgium &
		Solar &
		9,198 &
		3,066 &
		3,066 &
		15,330 \\
		
		BE-Wind &
		Belgium &
		Wind &
		8,383 &
		2,794 &
		2,796 &
		13,973 \\
		
		FR-Solar &
		France &
		Solar &
		9,198 &
		3,066 &
		3,067 &
		15,331 \\
		
		FR-Wind &
		France &
		Wind &
		9,198 &
		3,066 &
		3,067 &
		15,331 \\
		
		DE-Solar &
		Germany &
		Solar &
		9,202 &
		3,067 &
		3,068 &
		15,337 \\
		
		DE-Wind &
		Germany &
		Wind &
		9,202 &
		3,067 &
		3,068 &
		15,337 \\
		
		ES-Solar &
		Spain &
		Solar &
		9,196 &
		3,065 &
		3,067 &
		15,328 \\
		
		ES-Wind &
		Spain &
		Wind &
		9,196 &
		3,065 &
		3,067 &
		15,328 \\
		
		\hline
	\end{tabular}
\end{table*}

Table~\ref{tab:dataset_characteristics} summarizes the renewable energy datasets used in the experimental evaluation. The study comprises eight forecasting tasks representing solar photovoltaic and wind power generation from Belgium, France, Germany, and Spain. The datasets exhibit different generation patterns and numbers of available observations, providing a diverse setting for evaluating the forecasting models. Each dataset was partitioned chronologically into 60\% training, 20\% validation, and 20\%
testing subsets while preserving temporal order. This chronological
partition prevents future observations from influencing model development and provides a realistic out-of-sample evaluation in which forecasts are generated using only information available from historical observations. 

\begin{figure*}[htbp]
	\centering
	\includegraphics[width=0.70\textwidth]
	{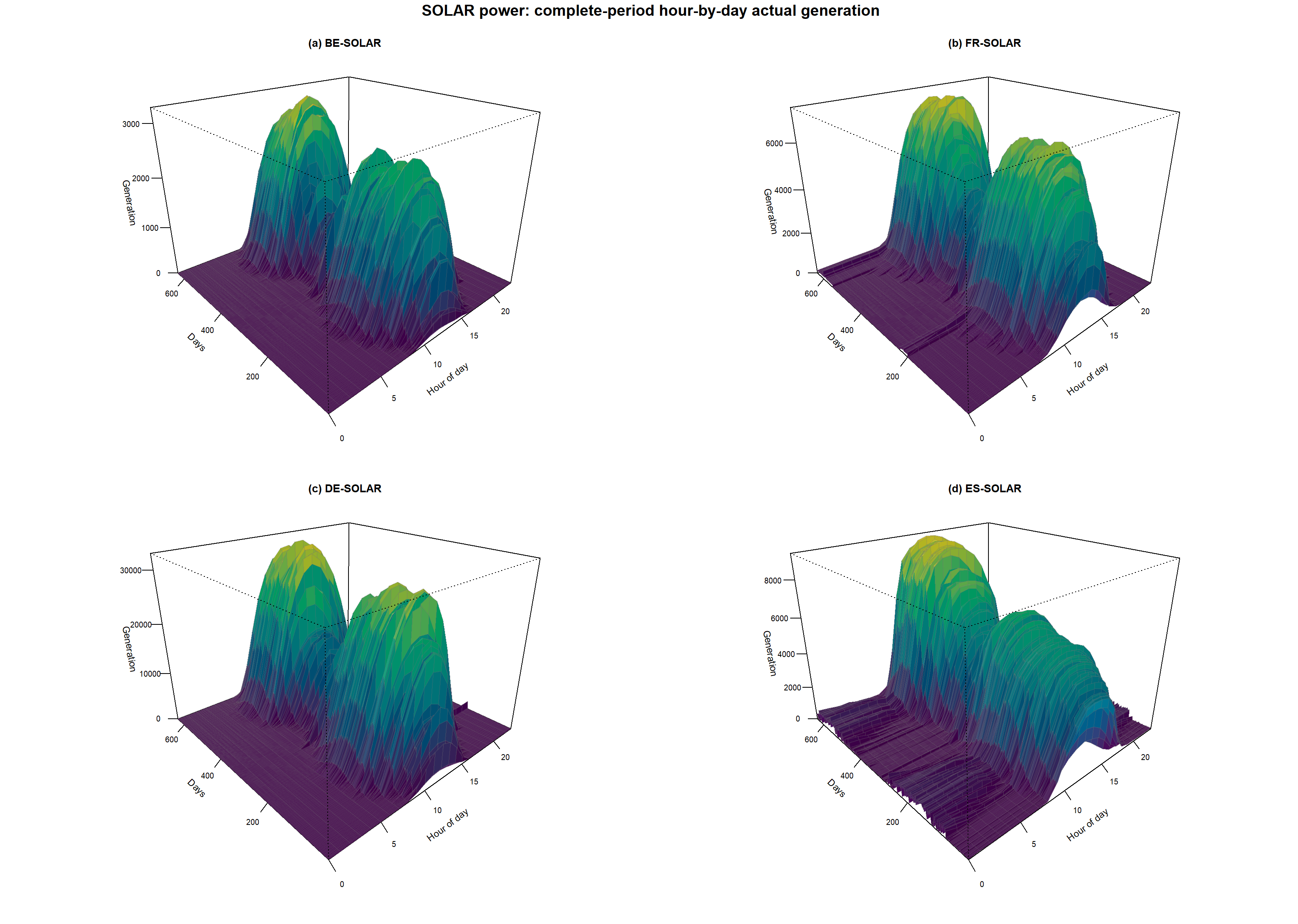}
	\caption{Three-dimensional hour-by-day representation of the complete
		solar power generation series for (a) Belgium, (b) France,
		(c) Germany, and (d) Spain.}
	\label{fig:actual_solar_3d}
\end{figure*}

\begin{figure*}[htbp]
	\centering
	\includegraphics[width=0.70\textwidth]
	{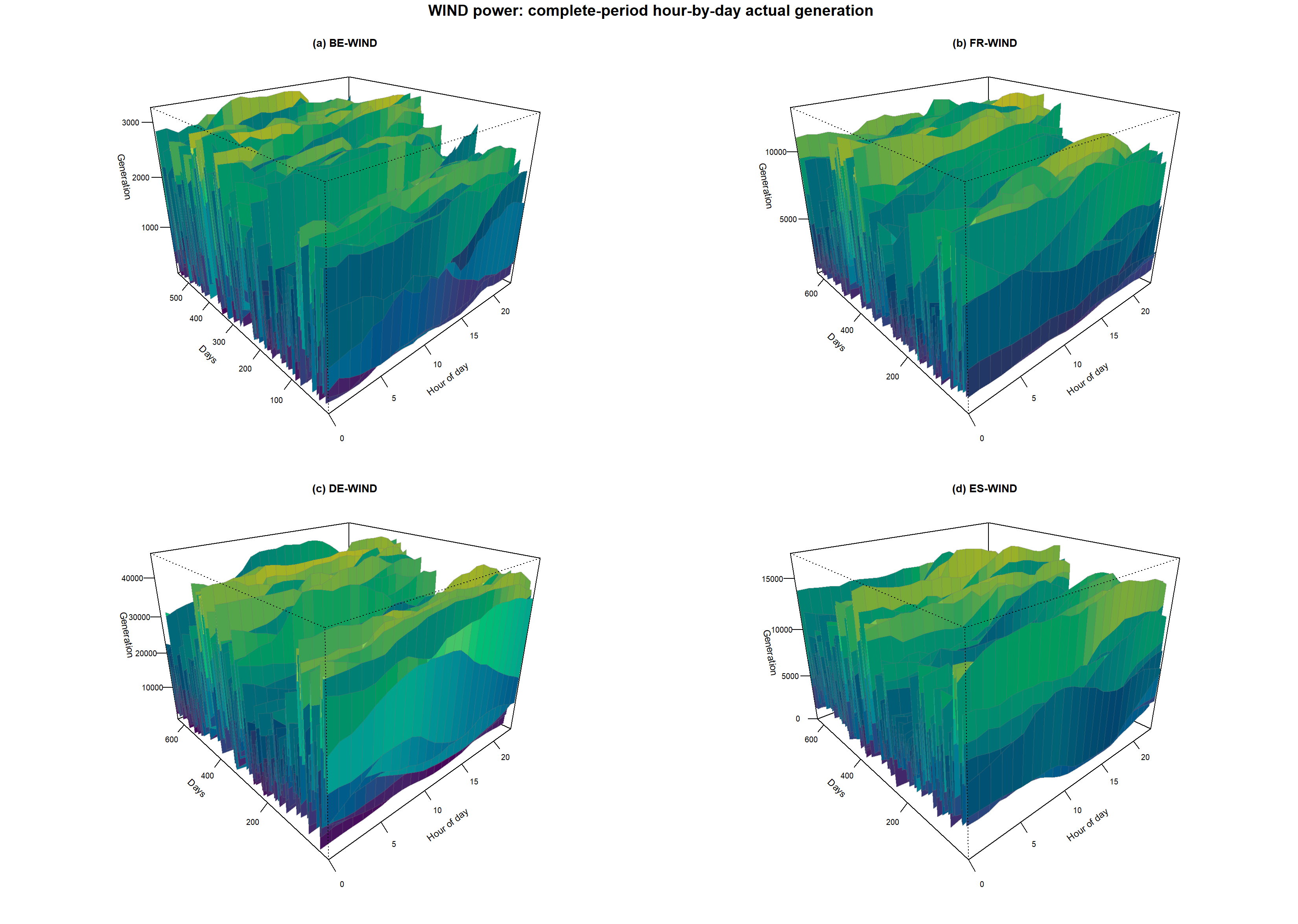}
	\caption{Three-dimensional hour-by-day representation of the complete
		wind power generation series for (a) Belgium, (b) France,
		(c) Germany, and (d) Spain.}
	\label{fig:actual_wind_3d}
\end{figure*}

Figures~\ref{fig:actual_solar_3d} and~\ref{fig:actual_wind_3d} provide three-dimensional hour-by-day representations of the complete available solar and wind generation series, respectively. The solar profiles in Fig.~\ref{fig:actual_solar_3d} exhibit a pronounced diurnal structure, with generation concentrated during daylight hours and substantial variation in daily magnitude across the observation period. The wind profiles in Fig.~\ref{fig:actual_wind_3d}, in contrast, show less regular
within-day behavior and stronger temporal variability across consecutive days. These contrasting temporal structures illustrate the heterogeneous forecasting characteristics of solar and wind generation and motivate evaluation of the proposed DCN-RF framework across both renewable energy sources.

\subsection{Analysis of the Clustering Stage}
\label{sec:clustering_results}

\begin{figure}[htbp]
	\centering
	\includegraphics[width=1\linewidth]{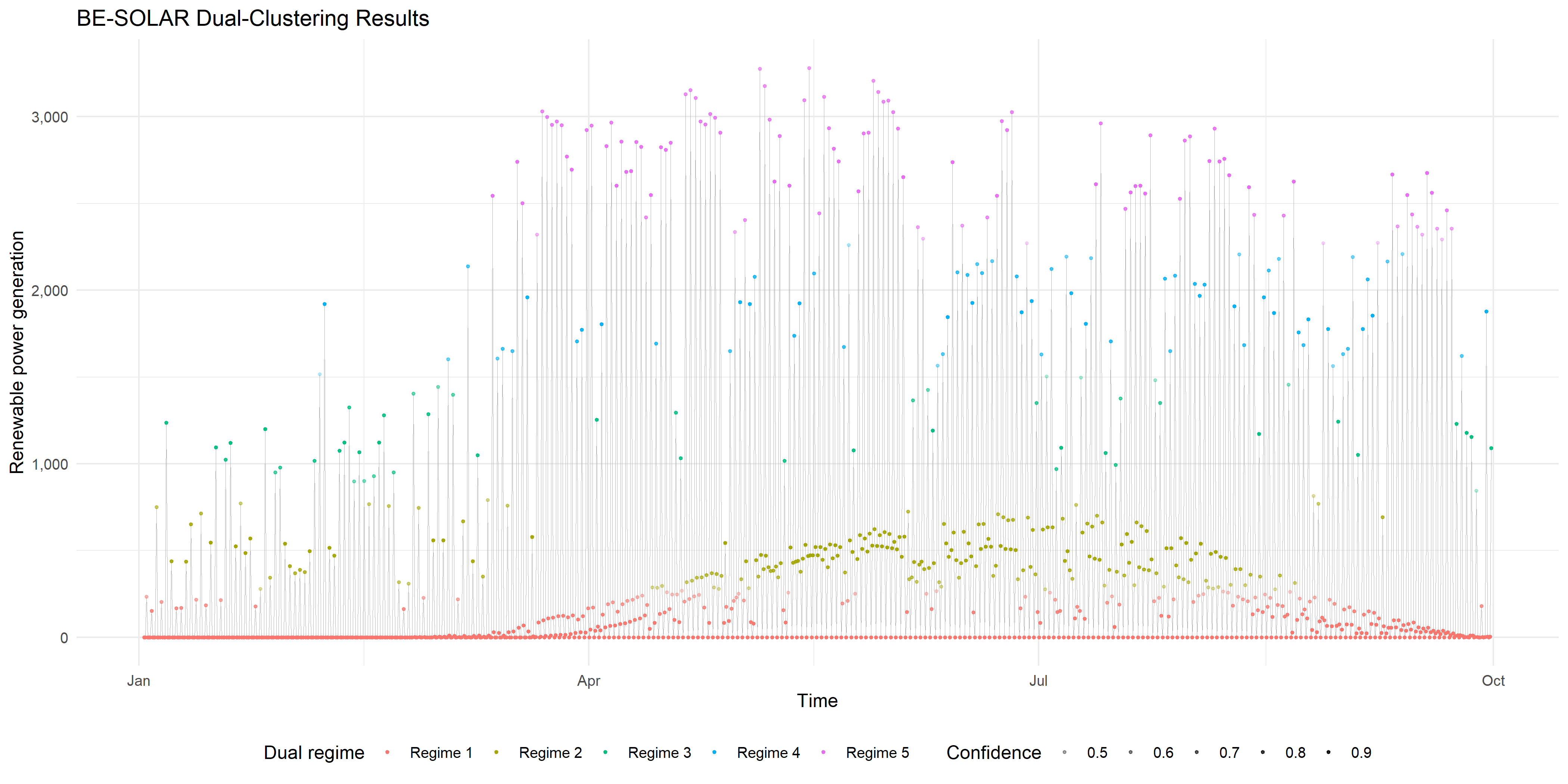}
	\caption{Representative dual-clustering results for the Belgium solar dataset.}
	\label{fig:dual_BE_SOLAR}
\end{figure}

The dual-clustering stage was evaluated across all eight renewable-generation datasets, comprising solar and wind power generation from Belgium, France, Germany, and Spain. For concise presentation, this section focuses on the Belgium solar and wind datasets.
Before examining forecasting performance, the clustering results were analyzed to determine whether the extracted regimes provide an interpretable representation of the operating conditions present in the renewable-generation series. The proposed framework combines Fuzzy C-Means (FCM) and K-Means clustering through reconstruction-error-based adaptive weighting. This formulation retains the gradual regime evidence provided by FCM while incorporating the complementary partition information obtained from K-Means. The resulting membership distribution is subsequently used to determine the dominant operating regime and to construct the corrected Truth, Indeterminacy, and Falsity descriptors employed by DCN-RF. Figure~\ref{fig:dual_BE_SOLAR} illustrates the resulting dual-clustering representation for the BE-SOLAR dataset. The identified regimes reflect the substantial variation in solar generation across the observation period. Low or near-zero generation is primarily associated with the lower-output
regimes, whereas observations with progressively greater generation are assigned to higher-output regimes. Importantly, the numerical regime labels represent categorical operating states rather than an ordinal predictor in the forecasting model. The degree of support for each regime is instead contained in the fused membership distribution, with the dominant-membership
value providing the Truth descriptor $T_i$. The adaptive fusion weights further indicate the relative contribution of the two clustering representations. These weights are determined from the
training-data reconstruction errors rather than being specified manually, allowing the relative influence of the two clustering methods to adapt to the characteristics of each renewable-generation series.

\begin{figure*}[htbp]
	\centering
	
	\centering
	\includegraphics[width=1\linewidth]{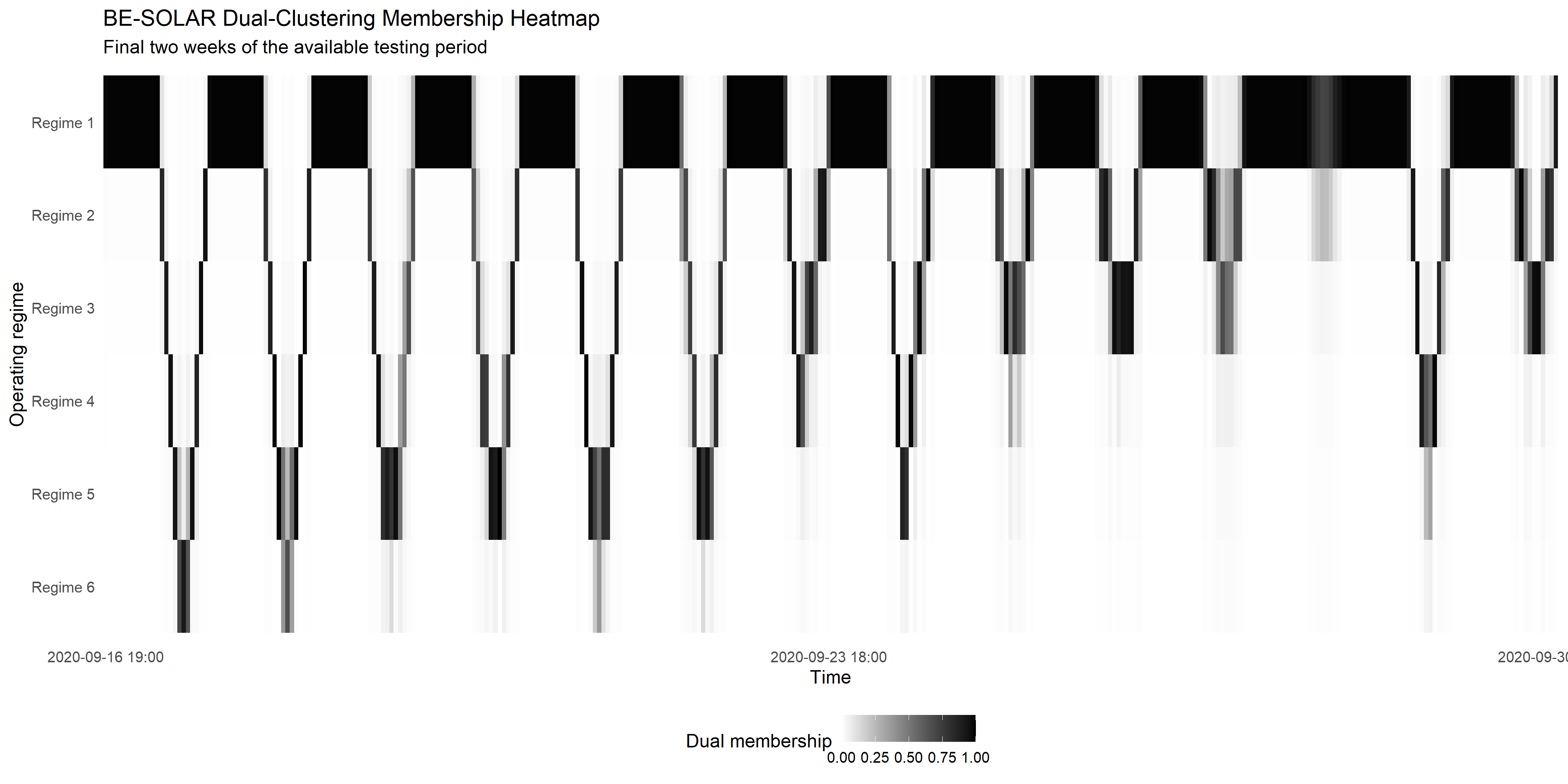}
	\caption{Dual-clustering membership heatmap for the Belgium solar dataset during the two weeks of the testing period.}
	\label{fig:heatmap_BE_SOLAR}
	
\end{figure*}

Figure~\ref{fig:heatmap_BE_SOLAR} provides further evidence of this behaviour by showing the fused membership distributions during the two weeks of the independent testing period. A clear recurring temporal structure is observed, with Regime~1 dominating extended low-generation periods and the higher regimes becoming active during successive stages of the daily solar generation cycle. The predominantly dark blocks indicate periods of strong
membership in particular regimes, whereas the grey transition bands indicate observations for which the membership is distributed across neighbouring regimes. The pattern also changes toward the end of the displayed period, where the activation of the higher regimes becomes less persistent, reflecting changes in the observed generation profile. Overall, Figure~\ref{fig:heatmap_BE_SOLAR} show that the dual-clustering stage represents solar generation as a sequence of recurring but non-discrete operating regimes with varying assignment certainty. This behaviour motivates the subsequent construction of the Truth, Indeterminacy, and Falsity descriptors, which summarize dominant-regime support, membership ambiguity, and disagreement between the FCM and K-Means
representations, respectively. These descriptors are then combined with the temporal predictors in the DCN-RF forecasting model.

\subsection{Solar Power Forecasting Performance}
\label{sec:solar_results}

Following the overall performance evaluation, this subsection examines the
predictive capability of the competing models for solar photovoltaic (PV)
power generation across Belgium, France, Germany, and Spain. Compared with
wind power generation, solar PV generation exhibits a pronounced daily cycle
governed by solar irradiance while remaining sensitive to short-term
meteorological variations, including cloud cover, atmospheric conditions,
and seasonal changes. Consequently, accurate forecasting requires models
capable of representing both regular temporal behaviour and nonlinear
short-term fluctuations. Table~\ref{tab:solar_results} summarizes the
one-step-ahead forecasting accuracy of the competing models. Evaluating geographically diverse datasets allows the forecasting approaches to be assessed under different climatic conditions, installed photovoltaic capacities, and generation characteristics.

The results show that DCN-RF provides strong and generally competitive
forecasting performance across the four solar datasets, although no single
model dominates every case. For Belgium, FCM-RF achieves the lowest RMSE
(102.28), MAE (54.71), and MSE (10,460.38), while DCN-RF remains extremely
close, with an RMSE of 102.51, MAE of 55.23, and MSE of 10,508.68. For
France, DCN-RF provides the best performance across all three measures,
achieving an RMSE of 223.91, MAE of 140.61, and MSE of 50,135.54. Similarly,
DCN-RF achieves the lowest errors for Germany, with an RMSE of 605.59,
MAE of 347.59, and MSE of 366,740.20, although FCM-RF remains very close
with an RMSE of 605.75. For Spain, DCN-RF also provides the best performance,
with an RMSE of 418.55, MAE of 213.62, and MSE of 175,186.50. Overall,
DCN-RF achieves the lowest one-step-ahead forecasting errors for three of
the four solar datasets and remains very close to the best-performing model
for Belgium, indicating that the proposed dual-clustering neutrosophic
framework provides robust and competitive forecasting performance across
heterogeneous solar PV generation conditions without implying universal
superiority over every benchmark. The quantitative differences among the clustering-based RF variants are small for several solar datasets; consequently, their relative performance is assessed using Table~\ref{tab:solar_results}, cross-dataset ranks, and paired statistical tests rather than visual overlap alone.

\begin{table*}[!htbp]
	\centering
	\caption{One-step-ahead forecasting performance for solar photovoltaic
		power generation. Lower RMSE, MAE, and MSE indicate better performance.}
	\label{tab:solar_results}
	
	\scriptsize
	\setlength{\tabcolsep}{4pt}
	\renewcommand{\arraystretch}{0.88}
	
	\begin{tabular}{llrrr}
		\toprule
		\textbf{Country} & \textbf{Model} &
		\textbf{RMSE} & \textbf{MAE} & \textbf{MSE} \\
		\midrule
		
		Belgium & DCN-RF &
		102.51 & 55.23 & 10,508.68 \\
		& RF-Benchmark & 283.76 & 177.28 & 80,517.51 \\
		& FCM-RF &
		\textbf{102.28} & \textbf{54.71} & \textbf{10,460.38} \\
		& KMC-RF & 102.49 & 55.24 & 10,504.87 \\
		& SVM & 263.76 & 195.04 & 69,567.00 \\
		& Na\"ive & 259.88 & 164.95 & 67,537.41 \\
		& Seasonal Na\"ive & 326.71 & 161.32 & 106,739.30 \\
		& ETS & 979.10 & 590.67 & 958,632.44 \\
		& ARIMA & 979.10 & 590.67 & 958,632.44 \\
		& SARIMA & 972.29 & 588.76 & 945,347.80 \\
		& Prophet & 3,476.47 & 2,287.90 & 12,085,880.00 \\
		
		\midrule
		
		France & DCN-RF &
		\textbf{223.91} & \textbf{140.61} & \textbf{50,135.54} \\
		& RF-Benchmark & 754.99 & 493.23 & 570,007.10 \\
		& FCM-RF & 238.51 & 147.31 & 56,885.23 \\
		& KMC-RF & 237.07 & 147.21 & 56,204.42 \\
		& SVM & 667.68 & 456.18 & 445,803.00 \\
		& Na\"ive & 676.79 & 432.08 & 458,043.70 \\
		& Seasonal Na\"ive & 463.20 & 237.33 & 214,550.90 \\
		& ETS & 4,002.15 & 3,525.89 & 16,017,220.00 \\
		& ARIMA & 3,847.93 & 3,362.43 & 14,806,540.00 \\
		& SARIMA & 3,917.26 & 3,427.60 & 15,344,910.00 \\
		& Prophet & 6,162.18 & 4,276.71 & 37,972,400.00 \\
		
		\midrule
		
		Germany & DCN-RF &
		\textbf{605.59} & \textbf{347.59} & \textbf{366,740.20} \\
		& RF-Benchmark & 2,854.91 & 1,817.72 & 8,150,496.00 \\
		& FCM-RF & 605.75 & 350.18 & 366,927.60 \\
		& KMC-RF & 611.36 & 350.68 & 373,762.70 \\
		& SVM & 2,800.07 & 2,103.83 & 7,840,386.00 \\
		& Na\"ive & 2,762.16 & 1,802.27 & 7,629,536.00 \\
		& Seasonal Na\"ive & 2,214.79 & 1,105.65 & 4,905,312.00 \\
		& ETS & 19,753.02 & 17,763.55 & 390,181,800.00 \\
		& ARIMA & 18,893.31 & 16,929.38 & 356,957,300.00 \\
		& SARIMA & 18,652.50 & 16,706.85 & 347,915,600.00 \\
		& Prophet & 35,562.97 & 25,726.07 & 1,264,725,000.00 \\
		
		\midrule
		
		Spain & DCN-RF &
		\textbf{418.55} & \textbf{213.62} & \textbf{175,186.50} \\
		& RF-Benchmark & 1,132.75 & 721.92 & 1,283,112.00 \\
		& FCM-RF & 425.01 & 222.98 & 180,634.30 \\
		& KMC-RF & 423.67 & 222.24 & 179,493.20 \\
		& SVM & 1,074.09 & 702.86 & 1,153,678.00 \\
		& Na\"ive & 1,086.40 & 649.51 & 1,180,266.00 \\
		& Seasonal Na\"ive & 939.11 & 474.34 & 881,927.40 \\
		& ETS & 5,280.13 & 4,344.29 & 27,879,750.00 \\
		& ARIMA & 5,737.35 & 4,793.28 & 32,917,140.00 \\
		& SARIMA & 5,260.46 & 4,407.59 & 27,672,470.00 \\
		& Prophet & 1,821.01 & 1,474.53 & 3,316,081.00 \\
		
		\bottomrule
	\end{tabular}
\end{table*}

\begin{figure}[!htbp]
	\centering
	\includegraphics[width=1\linewidth]{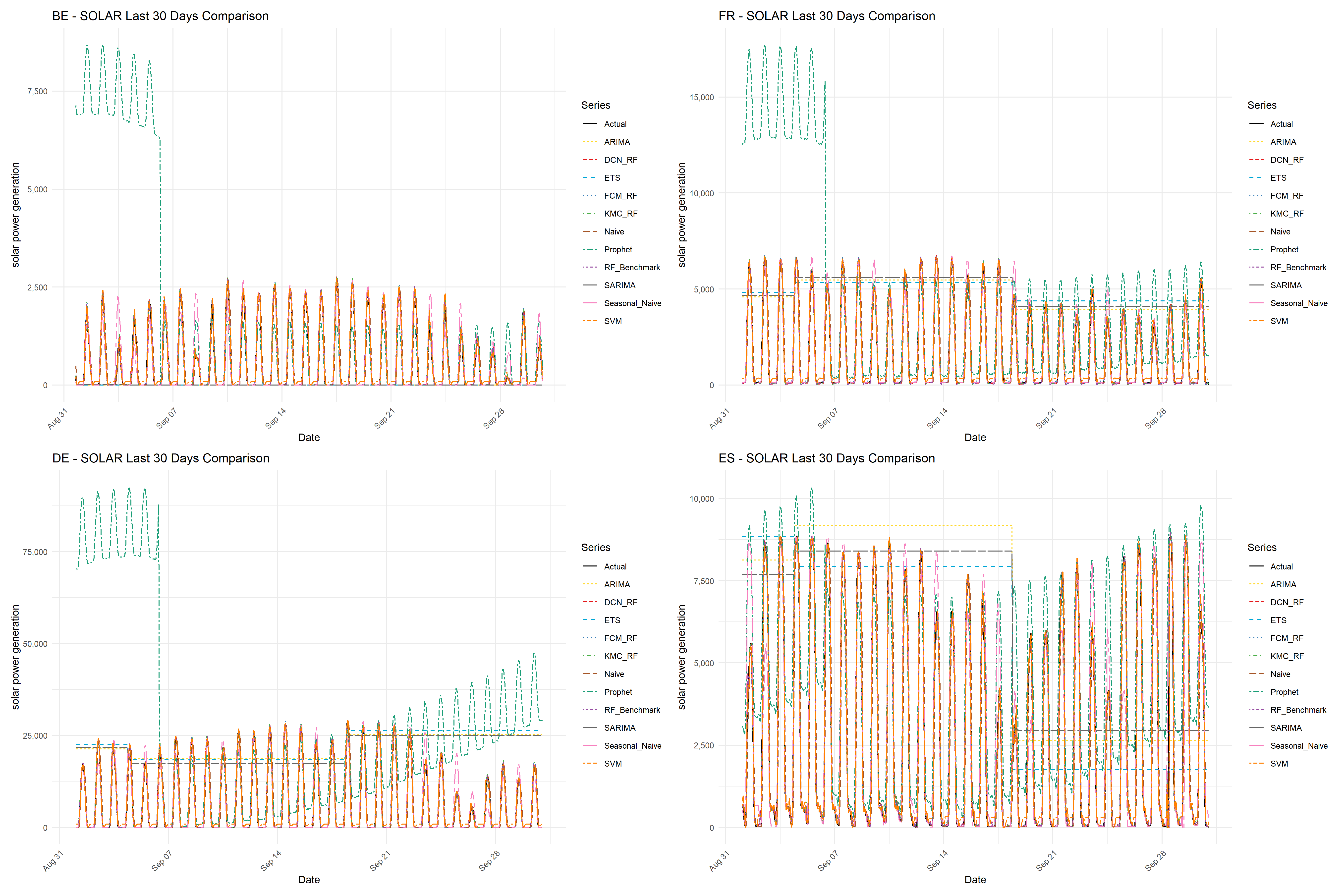}
	\caption{One-step-ahead forecasting performance of the competing models for Solar power generation across the independent testing datasets.}
	\label{fig:solar_forecasting}
\end{figure}

Figure~\ref{fig:solar_forecasting} provides a complementary visual comparison
of the observed and predicted solar PV generation over the final 30 days of
the test period for Belgium, France, Germany, and Spain. The observed series
exhibit the characteristic diurnal structure of solar generation, with
near-zero nighttime production followed by pronounced daytime peaks whose
magnitudes vary across days and countries. DCN-RF closely reproduces this
recurring temporal structure and generally follows the observed daytime
generation profiles. The FCM-RF and KMC-RF forecasts also closely track the
observed series, consistent with their competitive one-step-ahead errors and
the particularly small differences among the clustering-based RF approaches
for Belgium and Germany. In contrast, RF-Benchmark, SVM, and several
classical and persistence-based methods exhibit larger deviations during
particular periods, while Prophet produces especially large discrepancies
for some datasets. Because DCN-RF, FCM-RF, and KMC-RF visually overlap over
substantial portions of the test period, their relative forecasting
performance is more reliably distinguished by the quantitative error
measures reported in Table~\ref{tab:solar_results} and the subsequent
statistical and ranking analyses.

\subsection{Wind Forecasting Performance}
\label{sec:wind_results}

Table~\ref{tab:wind_results} shows that the proposed DCN-RF framework
provides strong and generally competitive one-step-ahead forecasting
performance across the four wind power generation datasets, although no
single model achieves the lowest error for every country and evaluation
measure. Wind generation is characterized by irregular fluctuations, abrupt
ramps, and weaker periodicity than solar PV generation, making short-term
prediction particularly challenging. Despite these characteristics, DCN-RF
achieves the lowest RMSE, MAE, and MSE for France, Germany, and Spain. For
France, DCN-RF obtains an RMSE of 269.21, MAE of 166.27, and MSE of
72,475.56, outperforming the competing models across all three measures.
For Germany, DCN-RF similarly achieves the best performance, with an RMSE
of 816.52, MAE of 588.05, and MSE of 666,702.30. For Spain, DCN-RF records
the lowest RMSE (447.33), MAE (262.80), and MSE (200,107.40), while FCM-RF
and KMC-RF remain close competitors. A slightly different pattern occurs
for Belgium, where KMC-RF achieves the lowest RMSE (166.35) and MSE
(27,670.73), whereas DCN-RF obtains the lowest MAE (106.79) and remains
very close in RMSE (166.73). Thus, the results do not indicate universal
dominance of DCN-RF; rather, they demonstrate that it is among the strongest
models across the geographically diverse wind datasets. Importantly, DCN-RF
outperforms the individual FCM-RF and KMC-RF configurations across all three
metrics for France, Germany, and Spain, while remaining highly competitive
with them for Belgium, supporting the usefulness of combining the two
clustering representations rather than employing either clustering component
independently.
\begin{table*}[!htbp]
	\centering
	\caption{One-step-ahead forecasting performance for wind power generation.
		Lower RMSE, MAE, and MSE indicate better performance.}
	\label{tab:wind_results}
	
	\scriptsize
	\setlength{\tabcolsep}{4pt}
	\renewcommand{\arraystretch}{0.88}
	
	\begin{tabular}{llrrr}
		\toprule
		\textbf{Country} & \textbf{Model} &
		\textbf{RMSE} & \textbf{MAE} & \textbf{MSE} \\
		\midrule
		
		Belgium & DCN-RF &
		166.73 & \textbf{106.79} & 27,797.97 \\
		& RF-Benchmark &
		180.95 & 116.96 & 32,743.69 \\
		& FCM-RF &
		166.89 & 107.28 & 27,853.04 \\
		& KMC-RF &
		\textbf{166.35} & 107.08 & \textbf{27,670.73} \\
		& SVM &
		172.18 & 117.47 & 29,647.04 \\
		& Na\"ive &
		171.05 & 108.10 & 29,257.07 \\
		& Seasonal Na\"ive &
		945.81 & 663.39 & 894,554.80 \\
		& ETS &
		897.51 & 667.92 & 805,522.50 \\
		& ARIMA &
		910.10 & 674.33 & 828,287.00 \\
		& SARIMA &
		912.74 & 675.42 & 833,087.40 \\
		& Prophet &
		1,233.88 & 878.62 & 1,522,471.00 \\
		
		\midrule
		
		France & DCN-RF &
		\textbf{269.21} & \textbf{166.27} & \textbf{72,475.56} \\
		& RF-Benchmark &
		328.22 & 215.63 & 107,726.00 \\
		& FCM-RF &
		269.69 & 168.39 & 72,731.43 \\
		& KMC-RF &
		270.76 & 168.13 & 73,312.57 \\
		& SVM &
		304.63 & 196.77 & 92,797.35 \\
		& Na\"ive &
		303.93 & 193.45 & 92,371.22 \\
		& Seasonal Na\"ive &
		2,115.40 & 1,400.39 & 4,474,936.00 \\
		& ETS &
		2,691.64 & 1,995.13 & 7,244,937.00 \\
		& ARIMA &
		2,631.76 & 1,935.12 & 6,926,145.00 \\
		& SARIMA &
		2,644.27 & 1,934.26 & 6,992,180.00 \\
		& Prophet &
		3,813.56 & 2,911.19 & 14,543,230.00 \\
		
		\midrule
		
		Germany & DCN-RF &
		\textbf{816.52} & \textbf{588.05} & \textbf{666,702.30} \\
		& RF-Benchmark &
		1,095.38 & 801.64 & 1,199,863.00 \\
		& FCM-RF &
		822.94 & 596.12 & 677,224.60 \\
		& KMC-RF &
		826.22 & 594.88 & 682,639.10 \\
		& SVM &
		1,022.54 & 760.82 & 1,045,598.00 \\
		& Na\"ive &
		1,017.19 & 742.30 & 1,034,683.00 \\
		& Seasonal Na\"ive &
		8,727.56 & 6,007.12 & 76,170,360.00 \\
		& ETS &
		7,934.52 & 5,906.86 & 62,956,540.00 \\
		& ARIMA &
		7,824.72 & 5,858.80 & 61,226,300.00 \\
		& SARIMA &
		7,848.58 & 5,877.98 & 61,600,150.00 \\
		& Prophet &
		11,860.58 & 9,248.21 & 140,673,300.00 \\
		
		\midrule
		
		Spain & DCN-RF &
		\textbf{447.33} & \textbf{262.80} & \textbf{200,107.40} \\
		& RF-Benchmark &
		538.44 & 363.05 & 289,922.50 \\
		& FCM-RF &
		448.18 & 265.32 & 200,860.90 \\
		& KMC-RF &
		447.91 & 264.99 & 200,622.30 \\
		& SVM &
		512.21 & 332.78 & 262,362.30 \\
		& Na\"ive &
		514.58 & 332.08 & 264,789.70 \\
		& Seasonal Na\"ive &
		2,839.25 & 2,227.11 & 8,061,342.00 \\
		& ETS &
		3,656.62 & 2,883.48 & 13,370,830.00 \\
		& ARIMA &
		3,586.89 & 2,810.85 & 12,865,810.00 \\
		& SARIMA &
		3,610.79 & 2,832.99 & 13,037,830.00 \\
		& Prophet &
		11,387.49 & 8,983.93 & 129,674,900.00 \\
		
		\bottomrule
	\end{tabular}
\end{table*}

\begin{figure}[!htbp]
	\centering
	\includegraphics[width=1\linewidth]{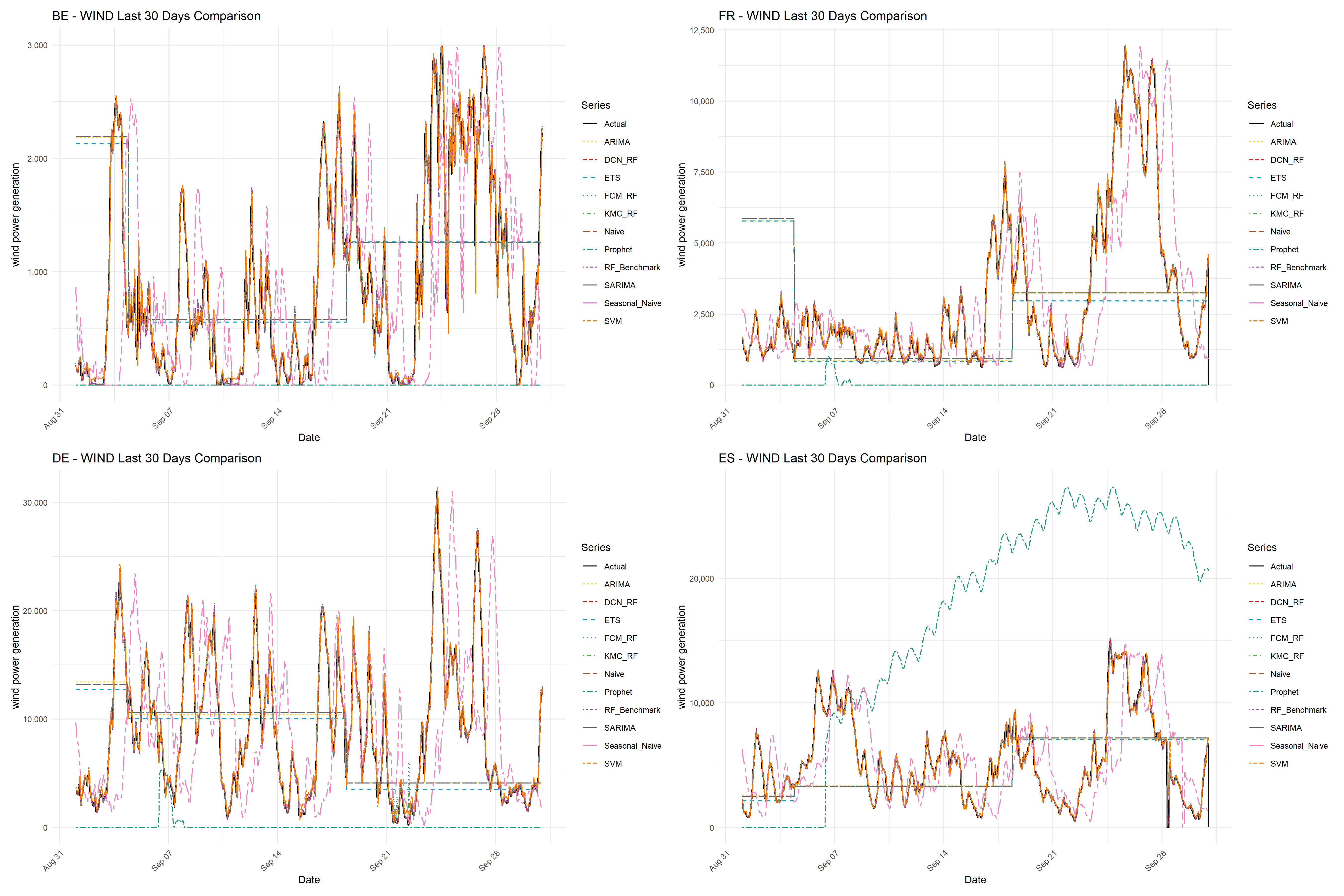}
	\caption{One-step-ahead forecasting performance of the competing models for Wind power generation across the independent testing datasets.}
	\label{fig:wind_forecasting}
\end{figure}

 Figure~\ref{fig:wind_forecasting} illustrates the corresponding 30-day
 forecasting behaviour for wind power generation. In contrast to solar PV,
 the wind datasets exhibit weaker deterministic periodicity, irregular
 fluctuations, abrupt ramps, and extended high- and low-generation regimes,
 making the forecasting task visibly more challenging. DCN-RF generally
 follows the major changes in observed wind generation and reproduces both
 low- and high-generation regimes across the four countries. The FCM-RF and
 KMC-RF forecasts also remain close to DCN-RF over substantial portions of
 the test period, consistent with the relatively small numerical differences
 among the clustering-based RF approaches. RF-Benchmark and SVM capture the
 broader temporal evolution but exhibit larger deviations during some rapidly
 changing periods, while several conventional time-series methods show more
 pronounced departures from the observed trajectories. Because the strongest
 models frequently overlap visually, particularly at shorter horizons, their
 relative forecasting performance is more reliably distinguished using the
 RMSE, MAE, and MSE values reported in Table~\ref{tab:wind_results}, together with
 the subsequent ranking and Diebold-Mariano analyses rather than trajectory
 plots alone.

\subsection{Multi-Horizon Robustness Analysis and Forecast Calibration}
\label{sec:calibration}

\begin{figure*}[htbp]
	\centering
	
	\begin{subfigure}[t]{0.49\textwidth}
		\centering
		\includegraphics[width=\linewidth]
		{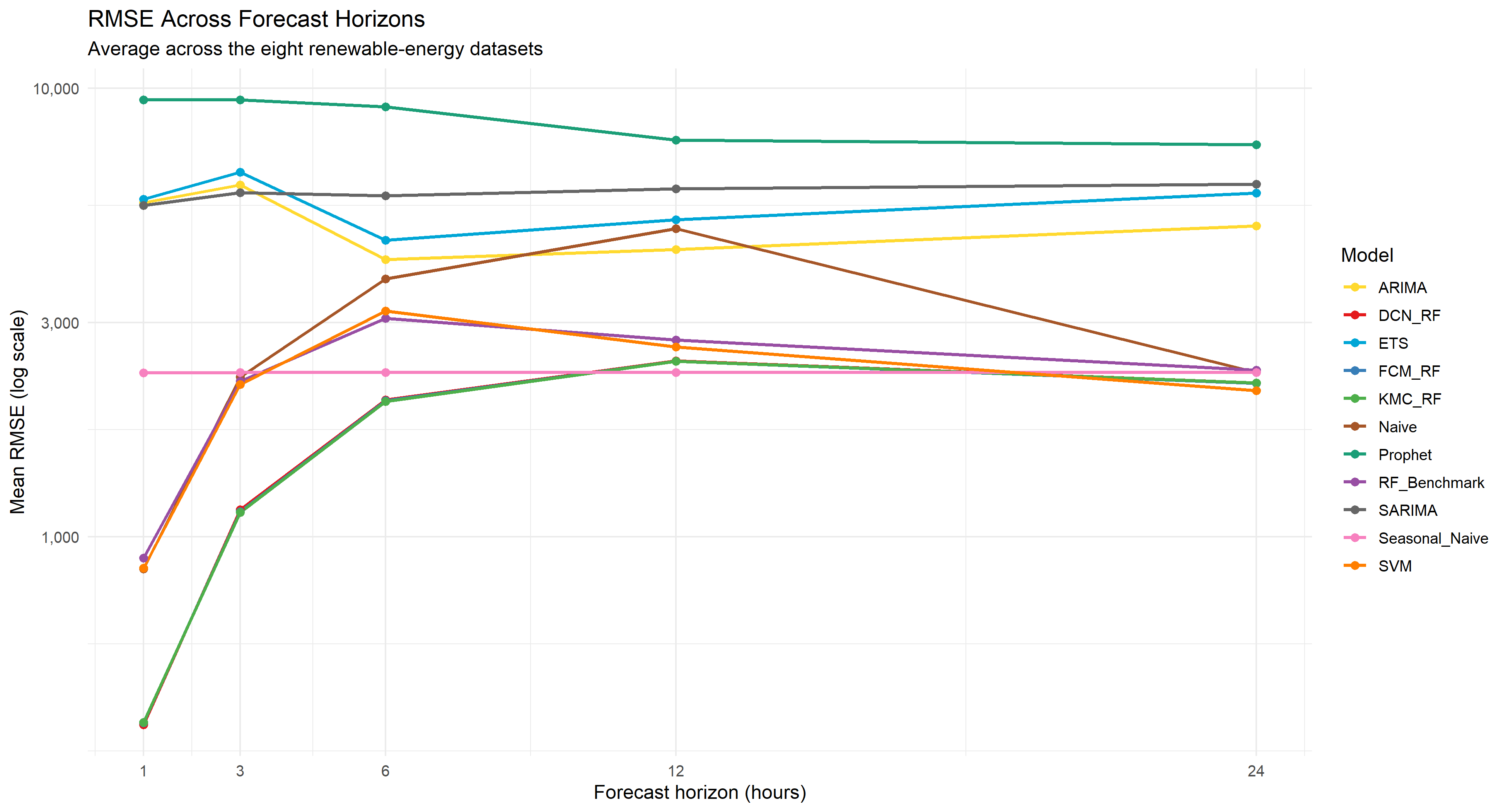}
		\caption{Mean RMSE across forecast horizons.}
		\label{fig:horizon_rmse}
	\end{subfigure}
	\hfill
	\begin{subfigure}[t]{0.49\textwidth}
		\centering
		\includegraphics[width=\linewidth]
		{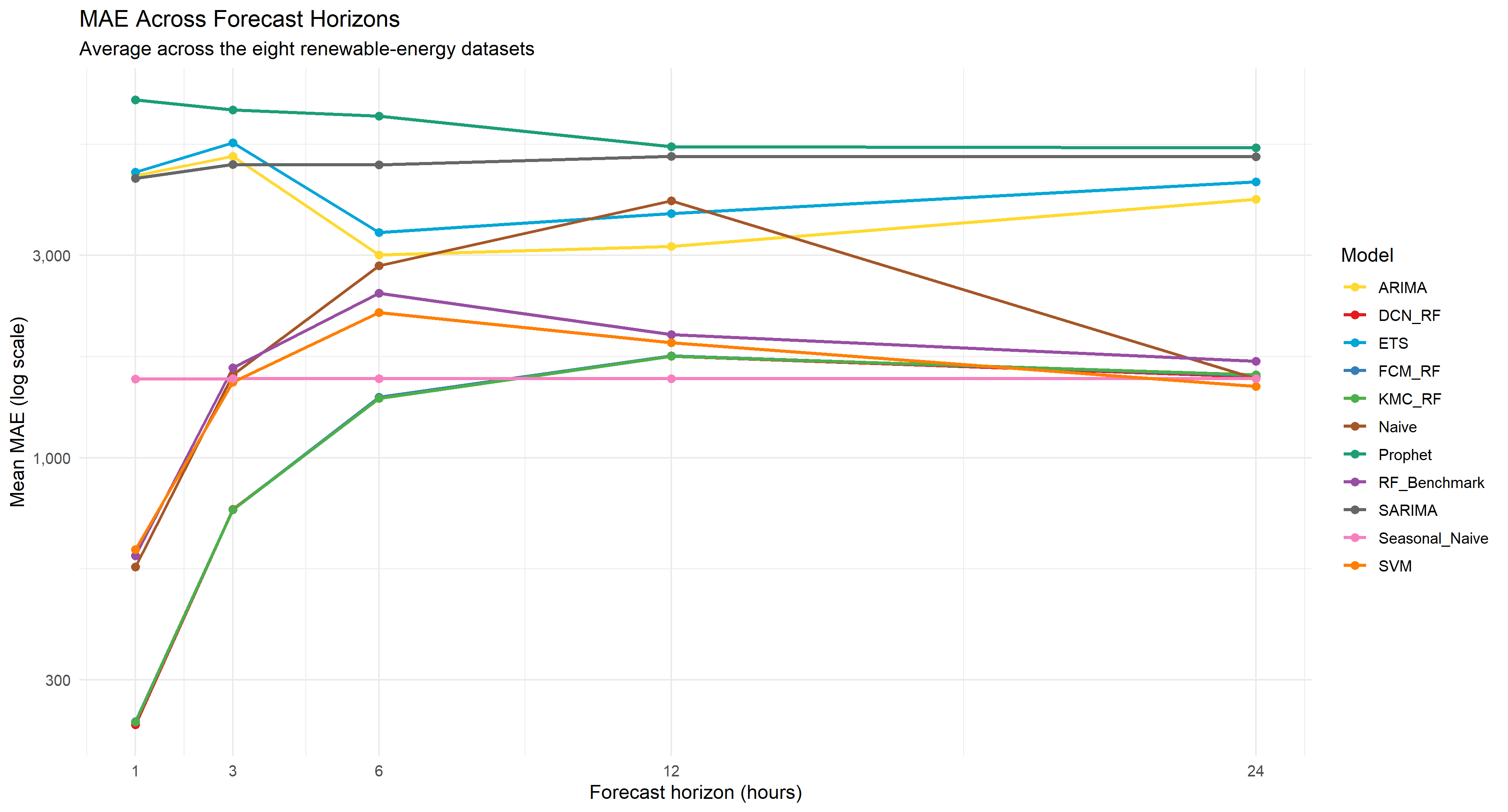}
		\caption{Mean MAE across forecast horizons.}
		\label{fig:horizon_mae}
	\end{subfigure}
	
	\caption{Average forecasting error across the eight renewable-energy
		datasets at horizons of $h=1$, $3$, $6$, $12$, and $24$ hours:
		(a) RMSE and (b) MAE. The vertical axes are presented on a logarithmic
		scale.}
	\label{fig:horizon_rmse_mae}
\end{figure*}

To complement the trajectory-based multi-horizon analysis,
Fig.~\ref{fig:horizon_rmse_mae} summarizes the mean RMSE and MAE of the competing forecasting methods across all eight renewable-energy datasets at $h=1$, $3$, $6$, $12$, and $24$ hours. The logarithmic scale facilitates comparison among methods with substantially different error magnitudes. As shown in Fig.~\ref{fig:horizon_rmse_mae}(a), the RF-based methods,
including DCN-RF, RF Benchmark, FCM-RF, and KMC-RF, form a comparatively low-RMSE group across the evaluated horizons. Their errors increase from the one-hour horizon as forecasting becomes more difficult, but remain substantially below several classical approaches. DCN-RF follows a stable error trajectory and remains closely competitive with the other RF-based
methods throughout the forecasting range.

A similar pattern is observed for MAE in Fig.~\ref{fig:horizon_rmse_mae}(b). The RF-based approaches exhibit relatively low average absolute errors, particularly at short horizons, while their performance becomes closer at longer horizons. In contrast, several traditional forecasting methods maintain considerably higher average errors across the evaluated horizons. Overall, the RMSE and MAE results confirm the expected horizon-dependent increase in forecasting difficulty while showing that DCN-RF maintains competitive and relatively stable performance from short-term to 24-hour-ahead forecasting. Because the RF-based methods are closely grouped, their relative
differences are further assessed using the dataset-level error measures and statistical comparisons rather than the aggregate curves alone.

\begin{figure*}[htbp]
	\centering
	\begin{subfigure}[t]{0.49\textwidth}
		\centering
		\includegraphics[width=\linewidth]{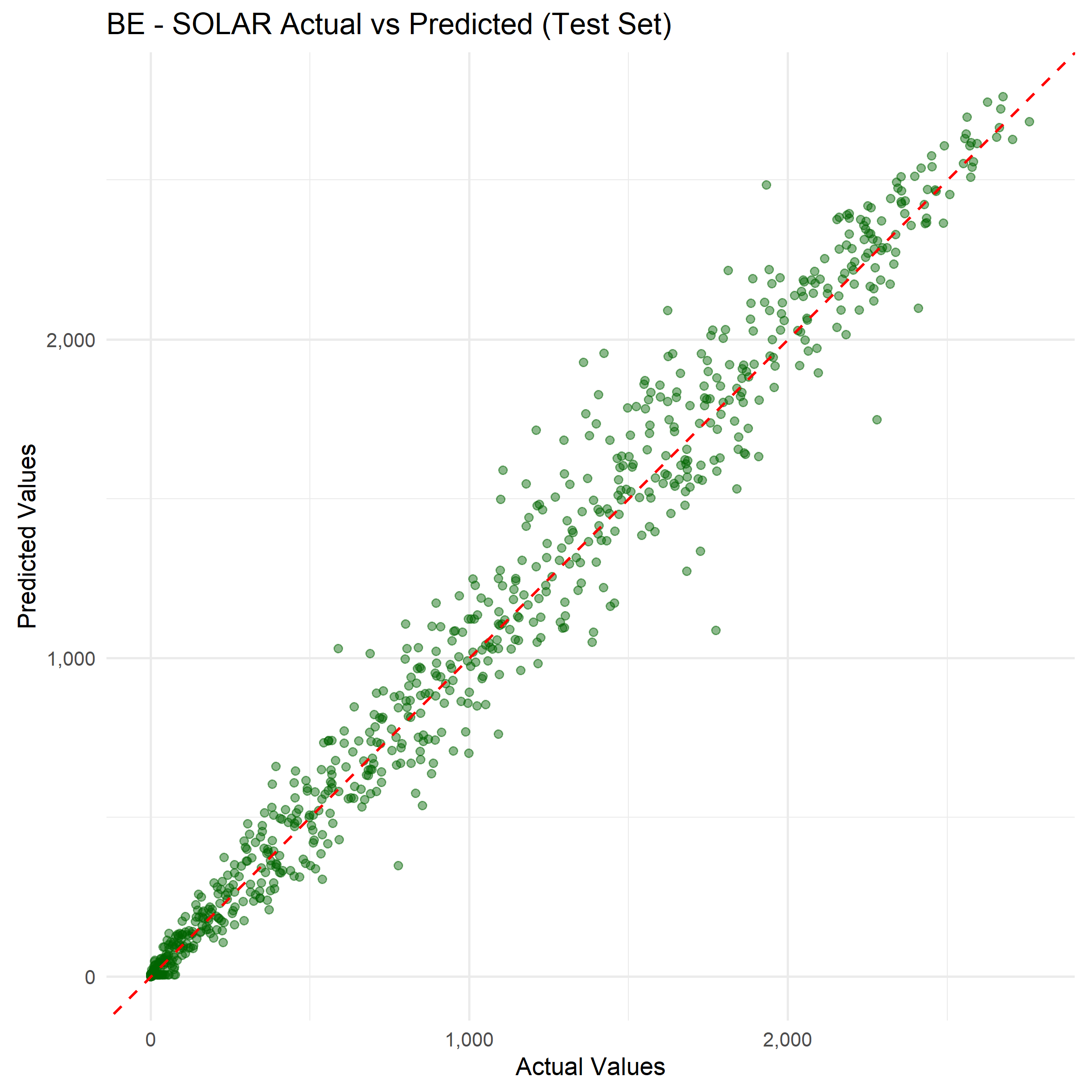}
		\caption{Belgium solar generation.}
		\label{fig:be_solar_calibration}
	\end{subfigure}
	\hfill
	\begin{subfigure}[t]{0.49\textwidth}
		\centering
		\includegraphics[width=\linewidth]{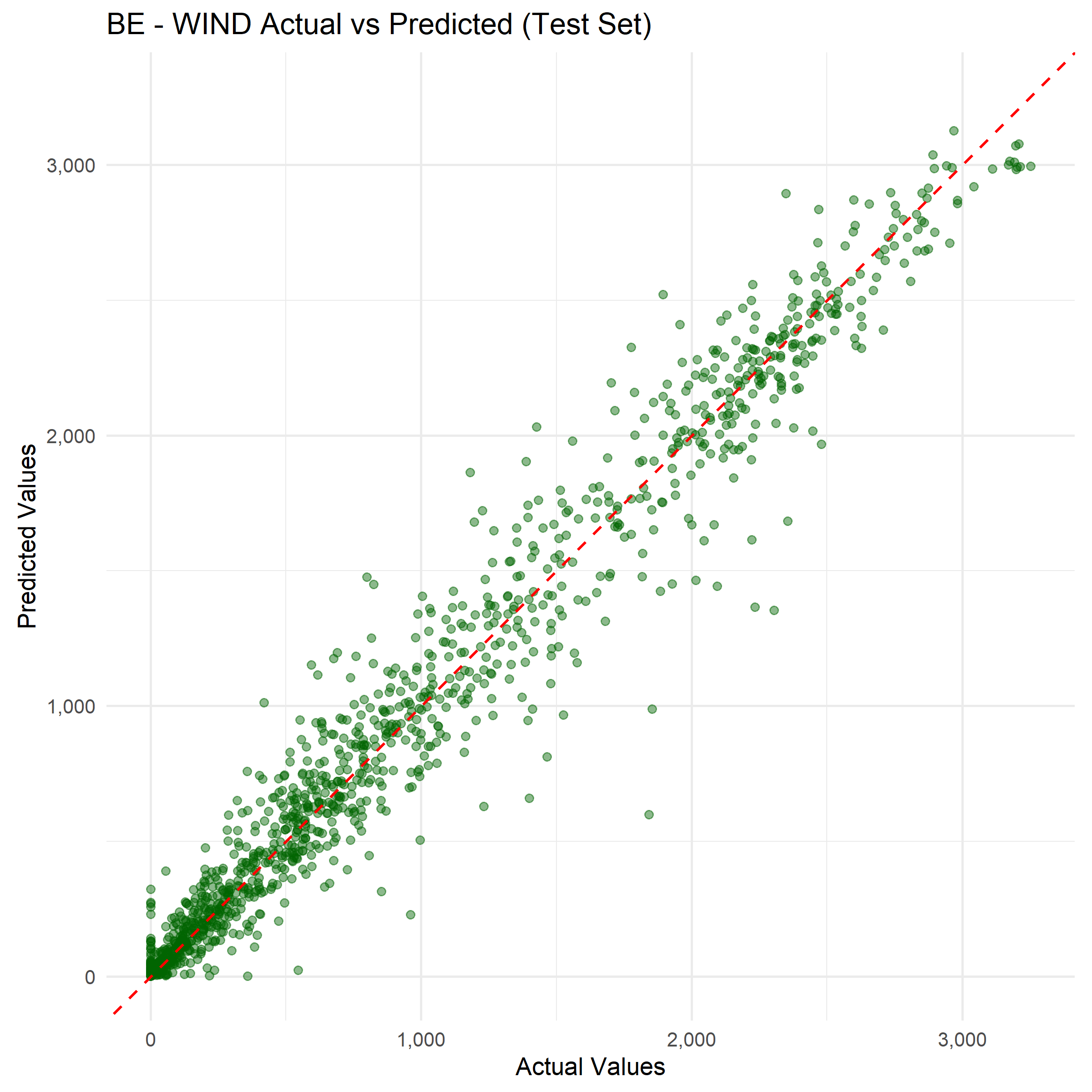}
		\caption{Belgium wind generation.}
		\label{fig:be_wind_calibration}
	\end{subfigure}
	\caption{Forecast calibration of the proposed DCN-RF model for Belgium.}
	\label{fig:scatter_belgium}
\end{figure*}

RMSE, MAE, and MSE summarize average point-forecast error but do not reveal scale-dependent dispersion or systematic bias. Figure~\ref{fig:scatter_belgium} therefore compares observations and point forecasts for the Belgium solar and wind test sets. The diagonal denotes perfect agreement. Because these are point-forecast scatter plots rather than probabilistic reliability diagrams, they assess agreement and bias visually; they do not establish probabilistic calibration.

For Belgium, both plots show a clear positive association and substantial concentration around the identity line, with dispersion increasing at higher output levels. The figures therefore complement the aggregate errors by indicating where residual magnitude changes across the operating range. Claims about all four countries are based on the reported error tables and multi-horizon tests; country-specific scatter plots for France, Germany, and Spain are not inferred from Fig.~\ref{fig:scatter_belgium}.

\subsection{Comparative Ranking Analysis}
\label{sec:ranking_analysis}

\begin{figure*}[htbp]
	\centering
	\begin{subfigure}[t]{1.0\textwidth}
		\centering
		\includegraphics[width=\linewidth,height=.41\textheight,keepaspectratio]{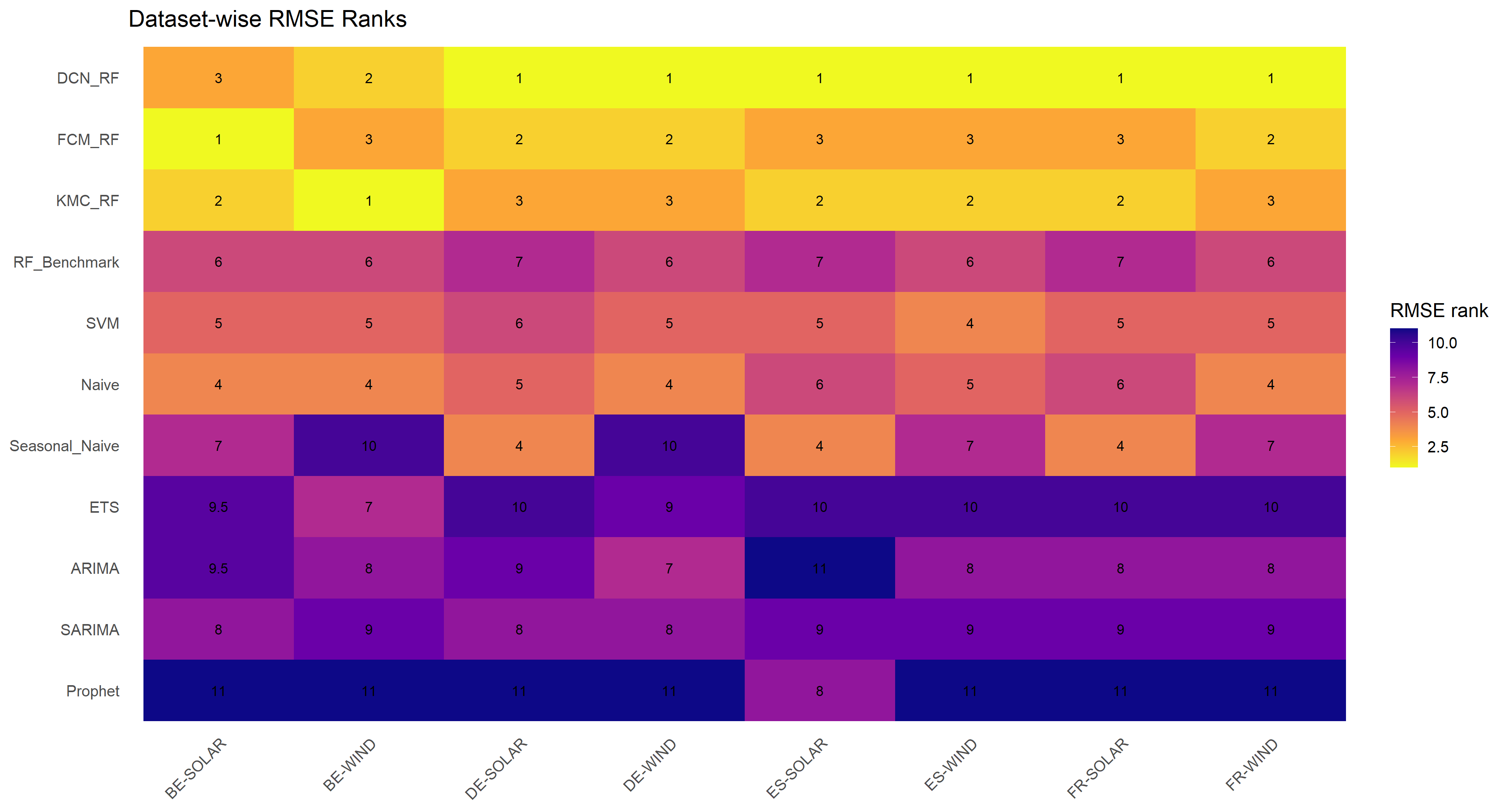}
		\caption{Dataset-wise RMSE ranks.}
		\label{fig:rank_heatmap}
	\end{subfigure}
	\hfill
	\begin{subfigure}[t]{1.0\textwidth}
		\centering
		\includegraphics[width=\linewidth,height=.41\textheight,keepaspectratio]{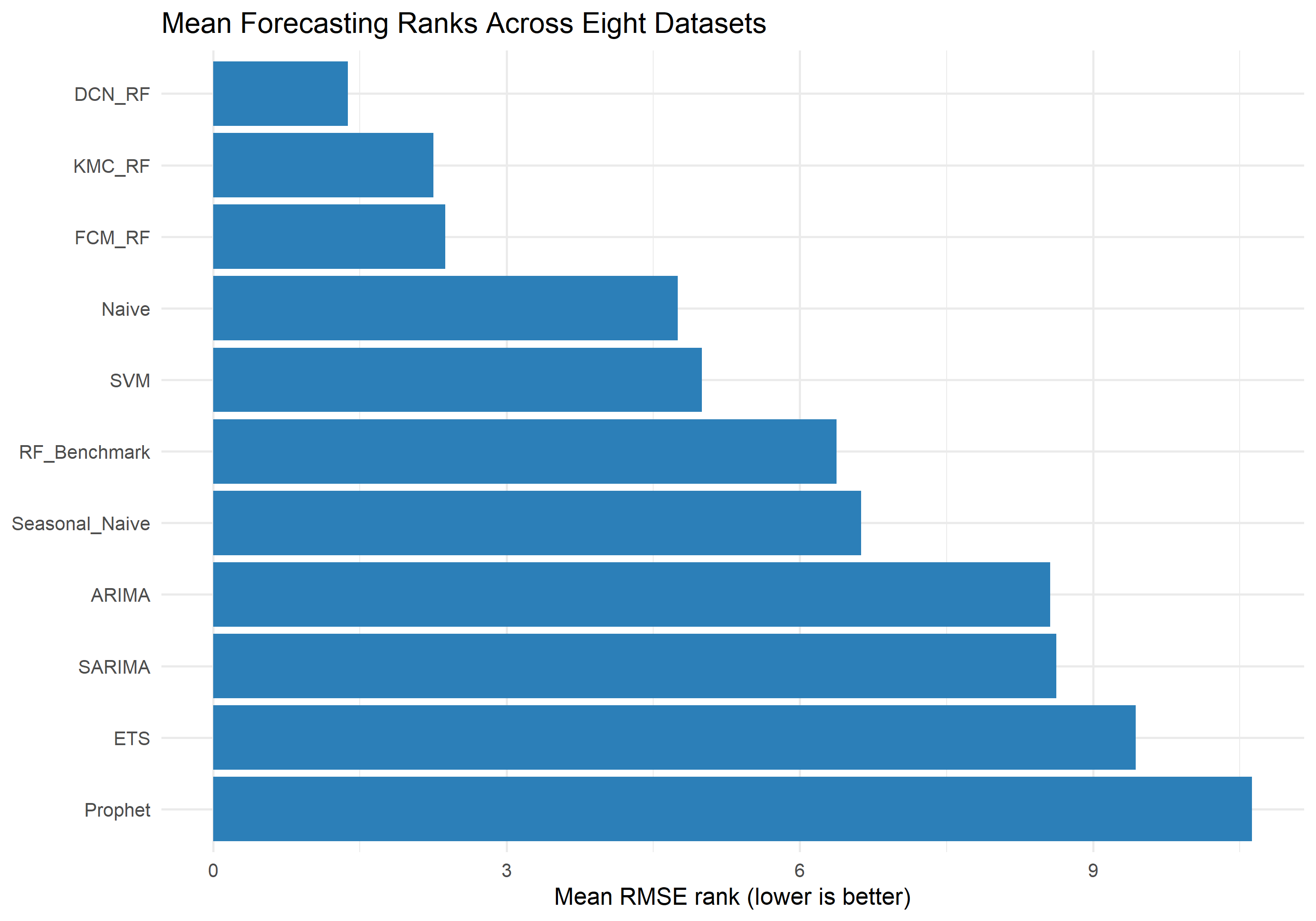}
		\caption{Mean RMSE ranks across all datasets.}
		\label{fig:mean_rank}
	\end{subfigure}
	\caption{Comparative RMSE ranking of DCN-RF and the benchmark forecasting models for one-step-ahead forecasting (h=1). Lower values indicate better forecasting performance. The heatmap presents dataset-specific rankings, whereas the bar chart summarizes the mean RMSE rank across the eight renewable-energy datasets.}
	\label{fig:rmse_rank_analysis}
\end{figure*}

Although RMSE, MAE, and MSE quantify forecasting accuracy, direct comparison
of absolute errors can be influenced by differences in renewable-generation
scales across countries. A ranking-based analysis therefore provides a
complementary assessment of the consistency of each model across the eight
forecasting tasks. Figure~\ref{fig:rank_heatmap} presents the dataset-wise
one-step-ahead RMSE ranks, while Fig.~\ref{fig:mean_rank} summarizes the
corresponding mean ranks. Lower rank values indicate better forecasting
performance.

The dataset-wise rankings show that DCN-RF is consistently among the
highest-ranked forecasting models across all eight renewable-generation
datasets. Specifically, DCN-RF achieves Rank~1 for DE-SOLAR, DE-WIND,
ES-SOLAR, ES-WIND, FR-SOLAR, and FR-WIND, Rank~2 for BE-WIND, and Rank~3
for BE-SOLAR. For Belgium, the individual clustering-based variants perform
slightly better: FCM-RF obtains Rank~1 for BE-SOLAR, whereas KMC-RF obtains
Rank~1 for BE-WIND. Nevertheless, DCN-RF occupies the leading position in
six of the eight forecasting tasks, demonstrating that its performance is
comparatively stable across heterogeneous solar and wind generation
conditions. The component models FCM-RF and KMC-RF also perform strongly,
generally occupying the next-best positions, whereas SVM, Naive, and
RF-Benchmark typically exhibit intermediate ranks.

The comparison further reveals clear differences among the competing
forecasting paradigms. The three clustering-based Random Forest approaches
form the strongest group overall, with DCN-RF followed by KMC-RF and
FCM-RF in terms of mean RMSE rank. In contrast, conventional statistical
and seasonal forecasting approaches generally occupy lower positions,
particularly ETS, ARIMA, SARIMA, and Prophet. The relatively weaker ranking
of the information-matched RF-Benchmark also indicates that the performance
of DCN-RF cannot be attributed solely to the underlying Random Forest
learner. Figure~\ref{fig:mean_rank} confirms this pattern: DCN-RF attains
the lowest mean one-step-ahead RMSE rank across the eight datasets, with a
mean rank of 1.375, compared with approximately 2.25 for KMC-RF and 2.38
for FCM-RF. Rather than attributing this improvement to feature enrichment
alone, the ranking results are consistent with the combined contribution
of complementary FCM and K-Means regime information, neutrosophic
uncertainty descriptors, membership-weighted local learning, and
validation-controlled forecast aggregation.

\subsection{Diebold-Mariano Statistical Comparison}
\label{sec:dm_test}

To determine whether the forecasting differences observed in the preceding
error and ranking analyses are statistically meaningful, paired
Diebold--Mariano (DM) tests were conducted between DCN-RF and each competing
forecasting model using temporally aligned out-of-sample forecast errors.
Unlike the preceding dataset-wise ranking analysis, which summarizes
one-step-ahead ($h=1$) RMSE performance, the DM analysis considers all five
forecasting horizons, $h\in\{1,3,6,12,24\}$. The null hypothesis assumes
equal predictive accuracy between the two models. For each comparison, the
loss differential was defined as the squared forecast loss of the competing
model minus that of DCN-RF; therefore, a positive loss differential favours
DCN-RF, whereas a negative value favours the comparator. To account for
multiple benchmark comparisons, Holm adjustment was applied to the
comparator-specific $p$-values within each dataset--forecast-horizon group,
and statistical significance was assessed at the 5\% level.

Across the 400 model--dataset--horizon comparisons, DCN-RF achieves
significantly lower forecast loss in 251 cases (62.75\%), while 134
comparisons (33.50\%) do not reject the null hypothesis of equal predictive
accuracy. Only 15 comparisons (3.75\%) significantly favour a competing
model. The strongest statistical advantages are observed against ETS and
SARIMA, with 38 significant DCN-RF wins out of 40 comparisons for each
model, followed by ARIMA and Prophet with 37 significant wins each.
Against the information-matched RF-Benchmark, DCN-RF records 30 significant
improvements, 10 statistically indistinguishable comparisons, and no
statistically significant losses. DCN-RF also obtains significant
advantages in 22 of 40 comparisons against Na\"ive and 21 of 40 comparisons
against SVM, with neither comparator recording a statistically significant
advantage over DCN-RF.

A more balanced pattern is observed for the two clustering-based component
models, which is consistent with their strong positions in the preceding
RMSE ranking analysis. Against FCM-RF, 31 of the 40 comparisons are
statistically indistinguishable, while six significantly favour DCN-RF and
three favour FCM-RF. Similarly, 33 comparisons with KMC-RF show no
significant difference, with five significant wins for DCN-RF and two for
KMC-RF. Seasonal Na\"ive produces the largest number of significant
competitor advantages, with 10 cases favouring Seasonal Na\"ive compared
with 17 significantly favouring DCN-RF and 13 showing no significant
difference. Taken together, the DM results complement the one-step-ahead
ranking analysis by showing that the favourable performance of DCN-RF is
not confined to $h=1$, but frequently extends across the evaluated
forecasting horizons. The statistical evidence is particularly strong
relative to the conventional statistical models and the information-matched
RF-Benchmark. At the same time, the predominantly non-significant
differences relative to FCM-RF and KMC-RF indicate that these
clustering-based approaches form a closely competitive group. Accordingly,
DCN-RF should be interpreted as frequently superior and consistently
competitive across datasets and forecasting horizons rather than as
universally dominant in every individual forecasting task.

\begin{table*}[htbp]
	\centering
	\caption{Summary of Holm-adjusted Diebold-Mariano comparisons between
		DCN-RF and the competing forecasting models.}
	\label{tab:dm_summary}
	\scriptsize
	\setlength{\tabcolsep}{5pt}
	\renewcommand{\arraystretch}{1.05}
	
	\begin{tabular}{lrrrr}
		\toprule
		\textbf{Comparator} &
		\textbf{Total} &
		\textbf{DCN-RF Better} &
		\textbf{No Significant Difference} &
		\textbf{Comparator Better} \\
		\midrule
		ETS              & 40 & 38 & 2  & 0 \\
		SARIMA           & 40 & 38 & 2  & 0 \\
		ARIMA            & 40 & 37 & 3  & 0 \\
		Prophet          & 40 & 37 & 3  & 0 \\
		RF-Benchmark     & 40 & 30 & 10 & 0 \\
		Na\"ive          & 40 & 22 & 18 & 0 \\
		SVM              & 40 & 21 & 19 & 0 \\
		Seasonal Na\"ive & 40 & 17 & 13 & 10 \\
		FCM-RF           & 40 & 6  & 31 & 3 \\
		KMC-RF           & 40 & 5  & 33 & 2 \\
		\midrule
		\textbf{Total} & \textbf{400} &
		\textbf{251} & \textbf{134} & \textbf{15} \\
		\bottomrule
	\end{tabular}
	
	\begin{flushleft}
		\scriptsize
		\textit{Note:} Statistical significance is determined using
		Holm-adjusted $p$-values at the 5\% level. Each comparator is evaluated
		over eight datasets and five forecasting horizons, yielding 40 comparisons
		per model.
	\end{flushleft}
\end{table*}

\subsection{Discussion}
\label{sec:discussion}

The experimental results demonstrate that the proposed Dual Clustering
Neutrosophic Random Forest (DCN-RF) framework provides accurate and
competitive renewable power generation forecasts across geographically
diverse solar and wind datasets. By integrating complementary information
from Fuzzy C-Means and K-Means clustering, the framework constructs
Truth, Indeterminacy, and Falsity descriptors representing dominant-regime
support, membership ambiguity, and disagreement between the two clustering
representations. These descriptors, together with the temporal predictors
and dominant operating regime, provide the Random Forest with additional
information about the underlying renewable-generation states. The benchmark
comparison reveals important differences among the competing forecasting
approaches. Na\"ive and Seasonal Na\"ive methods provide useful
persistence-based references but are generally less competitive under rapidly
changing generation conditions. ETS, ARIMA, SARIMA, and Prophet capture
temporal and seasonal structure but show substantially larger errors on
several datasets. SVM provides competitive performance in some forecasting
tasks, while the information-matched RF-Benchmark provides an important
reference for assessing whether the additional clustering-derived information
contributes predictive value beyond the underlying Random Forest learner.

The comparison between RF-Benchmark and DCN-RF is particularly informative
because both employ the same underlying Random Forest learning principle,
while DCN-RF additionally incorporates the proposed clustering-derived
neutrosophic representation and regime-adaptive learning mechanism. The
results do not indicate universal superiority of DCN-RF for every individual
forecasting task. At the one-step-ahead horizon, DCN-RF achieves Rank~1 for
six of the eight datasets, Rank~2 for BE-WIND, and Rank~3 for BE-SOLAR,
where the individual KMC-RF and FCM-RF models, respectively, obtain the
lowest RMSE. Nevertheless, DCN-RF remains consistently among the
highest-ranked approaches and achieves the lowest mean RMSE rank of 1.375
across all eight datasets. Moreover, the multi-horizon Diebold--Mariano
analysis shows 30 significant improvements and no significant losses against
RF-Benchmark across 40 comparisons. These results indicate that the proposed
framework provides a favourable balance between forecasting accuracy and
consistency across different countries, renewable-generation types, and
forecasting horizons.

The individual clustering-based models, FCM-RF and KMC-RF, also perform
strongly and constitute the closest competitors to DCN-RF in the overall
ranking analysis. However, DCN-RF achieves the best overall mean RMSE rank,
suggesting that combining the two clustering representations can provide a
more consistent forecasting architecture than relying on either representation
independently. The clustering analysis also shows that renewable generation
is characterized by recurring but non-discrete operating regimes with varying
assignment certainty. The resulting Truth, Indeterminacy, and Falsity
descriptors therefore provide the forecasting model with information about
regime confidence, ambiguity, and disagreement that is not explicitly
represented by temporal observations alone. The predominantly non-significant
DM differences against FCM-RF and KMC-RF nevertheless indicate that these
three clustering-based approaches form a closely competitive group.

Overall, the experimental evidence supports DCN-RF as a competitive and stable forecasting framework rather than a universally dominant model.
Its principal advantage is the integration of temporal information with complementary fuzzy and crisp clustering information through the corrected
neutrosophic representation and regime-adaptive forecasting architecture. The lowest overall mean RMSE rank, Rank~1 performance for six of the eight
one-step-ahead forecasting tasks, and favourable multi-horizon statistical comparisons indicate that this framework can improve the robustness of
Random Forest forecasting across heterogeneous solar and wind generation conditions. These characteristics make DCN-RF a promising framework for renewable-energy forecasting and related power-system decision-support
applications.

\section{Conclusions}
\label{sec:conclusion_futurework}

This paper proposed a Dual Clustering Neutrosophic Random Forest (DCN-RF) framework for renewable power generation forecasting. The framework combines Fuzzy C-Means and K-Means clustering through adaptive reconstruction-error weighting to construct Truth, Indeterminacy, and Falsity descriptors of regime support, ambiguity, and clustering disagreement. These descriptors,
together with temporal predictors and fused clustering information, are integrated with a global Random Forest and membership-weighted local Random Forest experts, while validation-based confidence gating and shrinkage are
used to stabilize the final forecasts. Experiments on eight solar and wind generation datasets from Belgium, France, Germany, and Spain demonstrate competitive and stable forecasting performance.
At the one-step-ahead horizon, DCN-RF achieves Rank~1 for six of the eight datasets and the lowest overall mean RMSE rank of 1.375. Across five forecasting horizons, the Diebold--Mariano analysis shows significantly lower forecast loss for DCN-RF in 251 of 400 comparisons, compared with only 15 significant losses. Notably, DCN-RF records 30 significant improvements and
no significant losses against the information-matched RF-Benchmark. FCM-RF and KMC-RF remain the closest clustering-based competitors, indicating that
DCN-RF should be interpreted as a robust and competitive framework rather than a universally superior model.

Overall, the results support the value of combining temporal dependence, complementary fuzzy and crisp operating regime discovery, neutrosophic structural-uncertainty descriptors, regime-specific learning, and validation-controlled
forecast aggregation within a unified multi-horizon architecture. Future work will develop an adaptive multidimen sional formulation incorporating meteorological, market, grid, and temporal variables; sliding-window updates under regime shifts; explicit missing-data, noise, and seasonal stress tests; probabilistic prediction intervals; and intrinsically
interpretable numerical-rule discovery.

\section*{Acknowledgement}
This publication is co-funded by the European Union’s Horizon Europe research and innovation program under the Marie Skłodowska-Curie COFUND Postdoctoral Programme grant agreement No. 101081355 (SMASH) and by the Republic of Slovenia and the European Union from the European Regional Development Fund.

\section*{Declaration of competing interest}
The authors declare that they have no known competing financial interests or personal relationships that could have appeared to influence the work reported in this paper.
\section*{Ethics statement}
Not applicable. This study uses aggregate renewable-energy generation time-series data and does not involve human participants, animals, or personal data.
\section*{Data availability}
The renewable-energy generation datasets used in this study consist of hourly solar photovoltaic and wind power generation time series for Belgium, France, Germany, and Spain. The data were obtained from publicly available energy-data 
sources. The processed datasets used for the experiments can be made available with the reproducibility materials associated with this study.
\section*{Code availability}
The reproducibility code implements the complete DCN-RF forecasting pipeline, including temporal feature construction, Fuzzy C-Means and K-Means clustering, 
adaptive clustering fusion, neutrosophic feature construction, global and membership-weighted local Random Forest learning, validation-based confidence 
gating and shrinkage, and direct multi-horizon forecasting. The code also implements the benchmark models, evaluation metrics, dataset-wise and mean-rank analyses, and Holm-adjusted Diebold--Mariano comparisons reported in this study. 
The code and supporting reproducibility materials will be made available upon publication.
\section*{Declaration of generative AI and AI-assisted technologies in the manuscript preparation process}
During the preparation of this manuscript, the authors used ChatGPT (OpenAI) for language refinement, manuscript organization, formatting assistance, and review of the computational implementation. The authors reviewed and verified all AI-assisted content, computational procedures, and reported results and take full responsibility for the content of the final manuscript.

\bibliographystyle{elsarticle-num}
\bibliography{refs}

@article{sorensen2023recent,
	title        = {Recent developments in multivariate wind and solar power forecasting},
	author       = {S{\o}rensen, Mikkel L and Nystrup, Peter and Bjerreg{\aa}rd, Mathias B and M{\o}ller, Jan K and Bacher, Peder and Madsen, Henrik},
	year         = 2023,
	journal      = {Wiley Interdisciplinary Reviews: Energy and Environment},
	publisher    = {Wiley Online Library},
	volume       = 12,
	number       = 2,
	pages        = {e465}
}

@article{hong2020energy,
	title        = {Energy forecasting: A review and outlook},
	author       = {Hong, Tao and Pinson, Pierre and Wang, Yi and Weron, Rafa{\l} and Yang, Dazhi and Zareipour, Hamidreza},
	year         = 2020,
	journal      = {IEEE Open Access Journal of Power and Energy},
	publisher    = {IEEE},
	volume       = 7,
	pages        = {376--388}
}

@article{pierro2022impact,
	title        = {Impact of PV/Wind Forecast Accuracy and National Transmission Grid Reinforcement on the Italian Electric System},
	author       = {Pierro, Marco and Liolli, Fabio Romano and Gentili, Damiano and Petitta, Marcello and Perez, Richard and Moser, David and Cornaro, Cristina},
	year         = 2022,
	journal      = {Energies},
	publisher    = {MDPI},
	volume       = 15,
	number       = 23,
	pages        = 9086
}

@inproceedings{macqueen1967some,
  title={Some methods for classification and analysis of multivariate observations},
  author={MacQueen, James},
  booktitle={Proceedings of the Fifth Berkeley Symposium on Mathematical Statistics and Probability, Volume 1: Statistics},
  volume={5},
  pages={281--298},
  year={1967},
  organization={University of California press}
}

@book{smarandache1998neutrosophy,
  publisher={American Research Press},
  title={Neutrosophy: neutrosophic probability, set, and logic: analytic synthesis \& synthetic analysis},
  author={Smarandache, Florentin},
  year={1998}
}

@article{zadeh1965fuzzy,
  title={Fuzzy sets},
  author={Zadeh, Lotfi Asker},
  journal={Information and control},
  volume={8},
  number={3},
  pages={338--353},
  year={1965},
  publisher={Elsevier}
}

@article{breiman2001random,
  title={Random forests},
  author={Breiman, Leo},
  journal={Machine learning},
  volume={45},
  pages={5--32},
  year={2001},
  publisher={Springer}
}

@article{basmadjian2023assessing,
	title        = {Assessing ARIMA-Based Forecasts for the Percentage of Renewables in Germany: Insights and Lessons for the Future},
	author       = {Basmadjian, Robert and Shaafieyoun, Amirhossein},
	year         = 2023,
	journal      = {Energies},
	publisher    = {MDPI},
	volume       = 16,
	number       = 16,
	pages        = 6005
}

@article{iung2023review,
	title        = {A review on modeling variable renewable energy: complementarity and spatial--temporal dependence},
	author       = {Iung, Anderson Mitterhofer and Cyrino Oliveira, Fernando Luiz and Marcato, Andr{\'e} Lu{\'\i}s Marques},
	year         = 2023,
	journal      = {Energies},
	publisher    = {MDPI},
	volume       = 16,
	number       = 3,
	pages        = 1013
}

@article{safaei2023adaptation,
	title        = {Adaptation of high spatio-temporal resolution weather/load forecast in real-world distributed energy-system operation},
	author       = {Safaei Pirooz, Amir Ali and Sanjari, Mohammad J and Kim, Young-Jin and Moore, Stuart and Turner, Richard and Weaver, Wayne W and Srinivasan, Dipti and Guerrero, Josep M and Shahidehpour, Mohammad},
	year         = 2023,
	journal      = {Energies},
	publisher    = {MDPI},
	volume       = 16,
	number       = 8,
	pages        = 3477
}

@article{benti2023forecasting,
	title        = {Forecasting renewable energy generation with machine learning and deep learning: Current advances and future prospects},
	author       = {Benti, Natei Ermias and Chaka, Mesfin Diro and Semie, Addisu Gezahegn},
	year         = 2023,
	journal      = {Sustainability},
	publisher    = {MDPI},
	volume       = 15,
	number       = 9,
	pages        = 7087
}

@article{wu2021ensemble,
	title        = {An ensemble neural network based on variational mode decomposition and an improved sparrow search algorithm for wind and solar power forecasting},
	author       = {Wu, Zhiqiang and Wang, Bo},
	year         = 2021,
	journal      = {IEEE Access},
	publisher    = {IEEE},
	volume       = 9,
	pages        = {166709--166719}
}

@article{alkandari2024solar,
	title        = {Solar power generation forecasting using ensemble approach based on deep learning and statistical methods},
	author       = {AlKandari, Mariam and Ahmad, Imtiaz},
	year         = 2024,
	journal      = {Applied Computing and Informatics},
	publisher    = {Emerald Publishing Limited},
	volume       = 20,
	number       = {3/4},
	pages        = {231--250}
}

@article{mahmud2021machine,
	title        = {Machine learning based PV power generation forecasting in alice springs},
	author       = {Mahmud, Khizir and Azam, Sami and Karim, Asif and Zobaed, Sm and Shanmugam, Bharanidharan and Mathur, Deepika},
	year         = 2021,
	journal      = {IEEE Access},
	publisher    = {IEEE},
	volume       = 9,
	pages        = {46117--46128}
}

@article{akhter2019review,
	title        = {Review on forecasting of photovoltaic power generation based on machine learning and metaheuristic techniques},
	author       = {Akhter, Muhammad Naveed and Mekhilef, Saad and Mokhlis, Hazlie and Mohamed Shah, Noraisyah},
	year         = 2019,
	journal      = {IET Renewable Power Generation},
	publisher    = {Wiley Online Library},
	volume       = 13,
	number       = 7,
	pages        = {1009--1023}
}

@article{lin2018multi,
	title        = {A multi-model combination approach for probabilistic wind power forecasting},
	author       = {Lin, You and Yang, Ming and Wan, Can and Wang, Jianhui and Song, Yonghua},
	year         = 2019,
	journal      = {IEEE Transactions on Sustainable Energy},
	publisher    = {IEEE},
	volume       = 10,
	number       = 1,
	pages        = {226--237}
}

@inproceedings{moosavi2019learning,
	title        = {A learning-based approach for uncertainty analysis in numerical weather prediction models},
	author       = {Moosavi, Azam and Rao, Vishwas and Sandu, Adrian},
	year         = 2019,
	booktitle    = {Computational Science--ICCS 2019: 19th International Conference, Faro, Portugal, June 12--14, 2019, Proceedings, Part IV 19},
	pages        = {126--140},
	organization = {Springer}
}

@article{bauer2015quiet,
	title        = {The quiet revolution of numerical weather prediction},
	author       = {Bauer, Peter and Thorpe, Alan and Brunet, Gilbert},
	year         = 2015,
	journal      = {Nature},
	publisher    = {Nature Publishing Group UK London},
	volume       = 525,
	number       = 7567,
	pages        = {47--55}
}

@article{ibrahim2022machine,
	title        = {Machine learning for short-term load forecasting in smart grids},
	author       = {Ibrahim, Bibi and Rabelo, Luis and Gutierrez-Franco, Edgar and Clavijo-Buritica, Nicolas},
	year         = 2022,
	journal      = {Energies},
	publisher    = {MDPI},
	volume       = 15,
	number       = 21,
	pages        = 8079
}

@article{hu2024temporal,
	title        = {Temporal collaborative attention for wind power forecasting},
	author       = {Hu, Yue and Liu, Hanjing and Wu, Senzhen and Zhao, Yuan and Wang, Zhijin and Liu, Xiufeng},
	year         = 2024,
	journal      = {Applied Energy},
	publisher    = {Elsevier},
	volume       = 357,
	pages        = 122502
}

@article{wang2024adaptive,
  volume = {184},
	title        = {Adaptive expert fusion model for online wind power prediction},
	author       = {Wang, Renfang and Wu, Jingtong and Cheng, Xu and Liu, Xiufeng and Qiu, Hong},
	year         = 2025,
	journal      = {Neural Networks},
	publisher    = {Elsevier},
	pages        = 107022
}

@article{qiu2024novel,
	title        = {A novel temporal--spatial graph neural network for wind power forecasting considering blockage effects},
	author       = {Qiu, Hong and Shi, Kaikai and Wang, Renfang and Zhang, Liang and Liu, Xiufeng and Cheng, Xu},
	year         = 2024,
	journal      = {Renewable Energy},
	publisher    = {Elsevier},
	volume       = 227,
	pages        = 120499
}

@article{bezdek1984fcm,
	title        = {FCM: The fuzzy c-means clustering algorithm},
	author       = {Bezdek, James C and Ehrlich, Robert and Full, William},
	year         = 1984,
	journal      = {Computers \& geosciences},
	publisher    = {Elsevier},
	volume       = 10,
	number       = {2-3},
	pages        = {191--203}
}

@article{moonchai2020short,
  title={Short-term forecasting of renewable energy consumption: Augmentation of a modified grey model with a Kalman filter},
  author={Moonchai, Sompop and Chutsagulprom, Nawinda},
  journal={Applied Soft Computing},
  volume={87},
  pages={105994},
  year={2020},
  publisher={Elsevier}
}

@article{xu2025deep,
  title={Deep-learning-driven intelligent tool wear identification of high-precision machining with multi-scale CNN-BiLSTM-GCN},
  author={Xu, Zhicheng and Zhang, Baolong and Fan, Louis Luo and Yan, Edward Hengzhou and Li, Dongfang and Zhao, Zejia and Yip, Wai Sze and To, Suet},
  journal={Advanced Engineering Informatics},
  volume={65},
  pages={103234},
  year={2025},
  publisher={Elsevier}
}

@article{zheng2024interpretable,
  title={An interpretable prediction framework for multi-class situational awareness in conditionally automated driving},
  author={Zheng, Hongtao and Zhou, Tongtong and Han, Ting and Li, Shuo and Yu, Cong},
  journal={Advanced Engineering Informatics},
  volume={62},
  pages={102683},
  year={2024},
  publisher={Elsevier}
}

@article{gu2025explainable,
  title={Explainable seismic damage prediction model based on CELS-WOA-Stacking},
  author={Gu, Yi and Yang, Shichao and Zhou, Xu and Liu, Yongkang},
  journal={Advanced Engineering Informatics},
  volume={66},
  pages={103430},
  year={2025},
  publisher={Elsevier}
}

@article{wang2023tracking,
  title={Tracking and predicting technological knowledge interactions between artificial intelligence and wind power: Multimethod patent analysis},
  author={Wang, Jinfeng and Cheng, Lu and Feng, Lijie and Lin, Kuo-Yi and Zhang, Luyao and Zhao, Weiyu},
  journal={Advanced Engineering Informatics},
  volume={58},
  pages={102177},
  year={2023},
  publisher={Elsevier}
}

@article{wang2025novel,
  title={A novel remaining useful life prediction method under multiple operating conditions based on attention mechanism and deep learning},
  author={Wang, Jie and Lu, Zhong and Zhou, Jia and Schr{\"o}der, Kai-Uwe and Liang, Xihui},
  journal={Advanced Engineering Informatics},
  volume={64},
  pages={103083},
  year={2025},
  publisher={Elsevier}
}

@article{xu2024copula,
  title={A Copula network deconvolution-based direct correlation disentangling framework for explainable fault detection in semiconductor wafer fabrication},
  author={Xu, Hong-Wei and Qin, Wei and Hu, Jin-Hua and Sun, Yan-Ning and Lv, You-Long and Zhang, Jie},
  journal={Advanced Engineering Informatics},
  volume={59},
  pages={102272},
  year={2024},
  publisher={Elsevier}
}

@article{ang2022comprehensive,
  title={A comprehensive study of renewable energy sources: Classifications, challenges and suggestions},
  author={Ang, Tze-Zhang and Salem, Mohamed and Kamarol, Mohamad and Das, Himadry Shekhar and Nazari, Mohammad Alhuyi and Prabaharan, Natarajan},
  journal={Energy strategy reviews},
  volume={43},
  pages={100939},
  year={2022},
  publisher={Elsevier}
}

@article{lim2021nationwide,
  title={Nationwide sustainable renewable energy and Power-to-X deployment planning in South Korea assisted with forecasting model},
  author={Lim, Juin Yau and Safder, Usman and How, Bing Shen and Ifaei, Pouya and Yoo, Chang Kyoo},
  journal={Applied energy},
  volume={283},
  pages={116302},
  year={2021},
  publisher={Elsevier}
}

@incollection{atanassov1999intuitionistic,
  title={Intuitionistic fuzzy sets},
  author={Atanassov, Krassimir T},
  booktitle={Intuitionistic fuzzy sets: theory and applications},
  pages={1--137},
  year={1999},
  publisher={Springer}
}

@article{mendel2002type,
  title={Type-2 fuzzy sets made simple},
  author={Mendel, Jerry M and John, RI Bob},
  journal={IEEE Transactions on fuzzy systems},
  volume={10},
  number={2},
  pages={117--127},
  year={2002},
  publisher={IEEE}
}

@article{torra2010hesitant,
  title={Hesitant fuzzy sets},
  author={Torra, Vicen{\c{c}}},
  journal={International journal of intelligent systems},
  volume={25},
  number={6},
  pages={529--539},
  year={2010},
  publisher={Wiley Online Library}
}

@incollection{yager2015properties,
  title={Properties and applications of Pythagorean fuzzy sets},
  author={Yager, Ronald R},
  booktitle={Imprecision and Uncertainty in information representation and processing: new tools based on intuitionistic fuzzy sets and generalized nets},
  pages={119--136},
  year={2015},
  publisher={Springer}
}

@article{ye2014multicriteria,
  title={A multicriteria decision-making method using aggregation operators for simplified neutrosophic sets},
  author={Ye, Jun},
  journal={Journal of intelligent \& fuzzy systems},
  volume={26},
  number={5},
  pages={2459--2466},
  year={2014},
  publisher={SAGE Publications Sage UK: London, England}
}

@article{edalatpanah2024hybrid,
  title={A hybrid time series forecasting method based on neutrosophic logic with applications in financial issues},
  author={Edalatpanah, Seyyed Ahmad and Hassani, Farnaz Sheikh and Smarandache, Florentin and Sorourkhah, Ali and Pamucar, Dragan and Cui, Bing},
  journal={Engineering applications of artificial intelligence},
  volume={129},
  pages={107531},
  year={2024},
  publisher={Elsevier}
}

@article{abdel2019hybrid,
  title={A hybrid Neutrosophic multiple criteria group decision making approach for project selection},
  author={Abdel-Basset, Mohamed and Atef, Asmaa and Smarandache, Florentin},
  journal={Cognitive Systems Research},
  volume={57},
  pages={216--227},
  year={2019},
  publisher={Elsevier}
}

@misc{opsd2020timeseries,
  author    = {{Open Power System Data}},
  title     = {Data Package Time Series},
  year      = {2020},
  version   = {2020-10-06},
  publisher = {Open Power System Data},
  doi       = {10.25832/time_series/2020-10-06},
  url       = {https://doi.org/10.25832/time_series/2020-10-06},
  note      = {Hourly electricity load, wind and solar generation, capacity,
               and price data for European electricity systems},
  urldate   = {2026-08-18}
}

@article{iqbal2020hesitant,
  author = {Iqbal, Shafqat and Zhang, Chongqi},
  title = {A New Hesitant Fuzzy-Based Forecasting Method Integrated with Clustering and Modified Smoothing Approach},
  journal = {International Journal of Fuzzy Systems},
  year = {2020},
  volume = {22},
  number = {4},
  pages = {1104--1117},
  doi = {10.1007/s40815-020-00829-6}
}

@article{iqbal2026volatility,
  author = {Iqbal, Shafqat and Ly{\'o}csa, {\v{S}}tefan},
  title = {A Fuzzy Framework for Realized Volatility Prediction: Empirical Evidence From Equity Markets},
  journal = {Journal of Forecasting},
  year = {2026},
  volume = {45},
  number = {3},
  pages = {1261--1291},
  doi = {10.1002/for.70082}
}

\end{document}